\documentclass[10pt,twocolumn,letterpaper]{article}

\usepackage[pagenumbers]{cvpr}

\usepackage{multirow}

\newcommand{\method}{CAIT\xspace}

\newcommand{\pbase}{p_{0}}
\newcommand{\ptheta}{p_{\theta}}
\newcommand{\KL}{\mathrm{KL}}
\newcommand{\E}{\mathcal{E}}
\newcommand{\Pfac}{\mathcal{P}}

\newcommand{\redgain}[1]{\textsubscript{\,\textcolor{red}{#1}}}
\newcommand{\rowgroup}[1]{\multicolumn{12}{@{}l}{\textit{#1}}}

\definecolor{cvprblue}{rgb}{0.21,0.49,0.74}
\usepackage[pagebackref,breaklinks,colorlinks,allcolors=cvprblue]{hyperref}

\title{Reading More from the Kept Tokens:\\Receiver-Side Adaptation for Visual Token Compression}

\author{
Nihao Niu$^{1}$ \quad Muyun Wu$^{2}$ \quad Jingyuan Zhang$^{1}$ \quad Beibei Han$^{1}$\\
Yanning Hou$^{3}$ \quad Xiaoyun Wang$^{1}$ \quad Ke Xu$^{1,4,}$\setcounter{footnote}{1}\thanks{Corresponding author: {\tt xuke@ahu.edu.cn}}\\[4pt]
\normalsize $^{1}$School of Artificial Intelligence, Anhui University, Hefei, China\\
\normalsize $^{2}$University of Electronic Science and Technology of China, Chengdu, China\\
\normalsize $^{3}$College of Intelligence Science and Technology, National University of Defense Technology, Changsha, China\\
\normalsize $^{4}$State Key Laboratory of Opto-Electronic Information Acquisition and Protection Technology,\\
\normalsize Anhui University, Hefei, China
}

\begin{document}
\maketitle

\begin{abstract}
Visual token compression speeds up multimodal LLMs by keeping a small fraction of the visual tokens.
Many methods refine which tokens to keep, while the language model that answers from them, the receiver, stays unchanged although, to our knowledge, it was trained only on complete inputs.
We ask how much of the loss under compression arises on the receiver side.
Holding each compressor fixed and changing only the receiver, we find a loss that is shared across compressors and can be trained away.
We trace it to completeness bias: the receiver reads a compressed view as if it were complete.
It thus reads only part of the indirect evidence that the vision encoder spreads into other tokens and treats what it no longer sees as absent.
We propose Compression-Aware Invariance Tuning (CAIT), which trains a 0.07\% LoRA adapter so that predictions on randomly compressed views match the frozen model's own full-view predictions.
The full view is a fixed point of this objective, so the objective itself penalizes any change of full-token behavior.
The merged adapter adds no inference cost.
On Qwen2.5-VL-7B, one adapter improves all nine training-free compressors tested, including merging ones unseen in training, in all 27 settings from 5\% to 20\% budgets, by up to 6.2 points of mean retention.
It also improves a learned compressor, keeps every full-token score within 1.3\% of the base model, and transfers to LLaVA-OneVision-1.5-8B.
\end{abstract}

\section{Introduction}
\label{sec:intro}

A single high-resolution image can occupy thousands of visual tokens in a multimodal LLM, and token compression has become the main route to faster inference.
Compressors keep a small fraction of the tokens chosen by attention~\cite{chen2024fastv,yang2025visionzip}, by diversity or coverage~\cite{alvar2025divprune,ling2026gots}, by reconstruction error~\cite{ma2026apet} or by a learned scorer~\cite{zhu2025visionselector}.
Each new method changes which tokens to keep, so the loss under compression is treated as a problem of selection alone.

\begin{figure}[t]
  \centering
  \includegraphics[width=\linewidth]{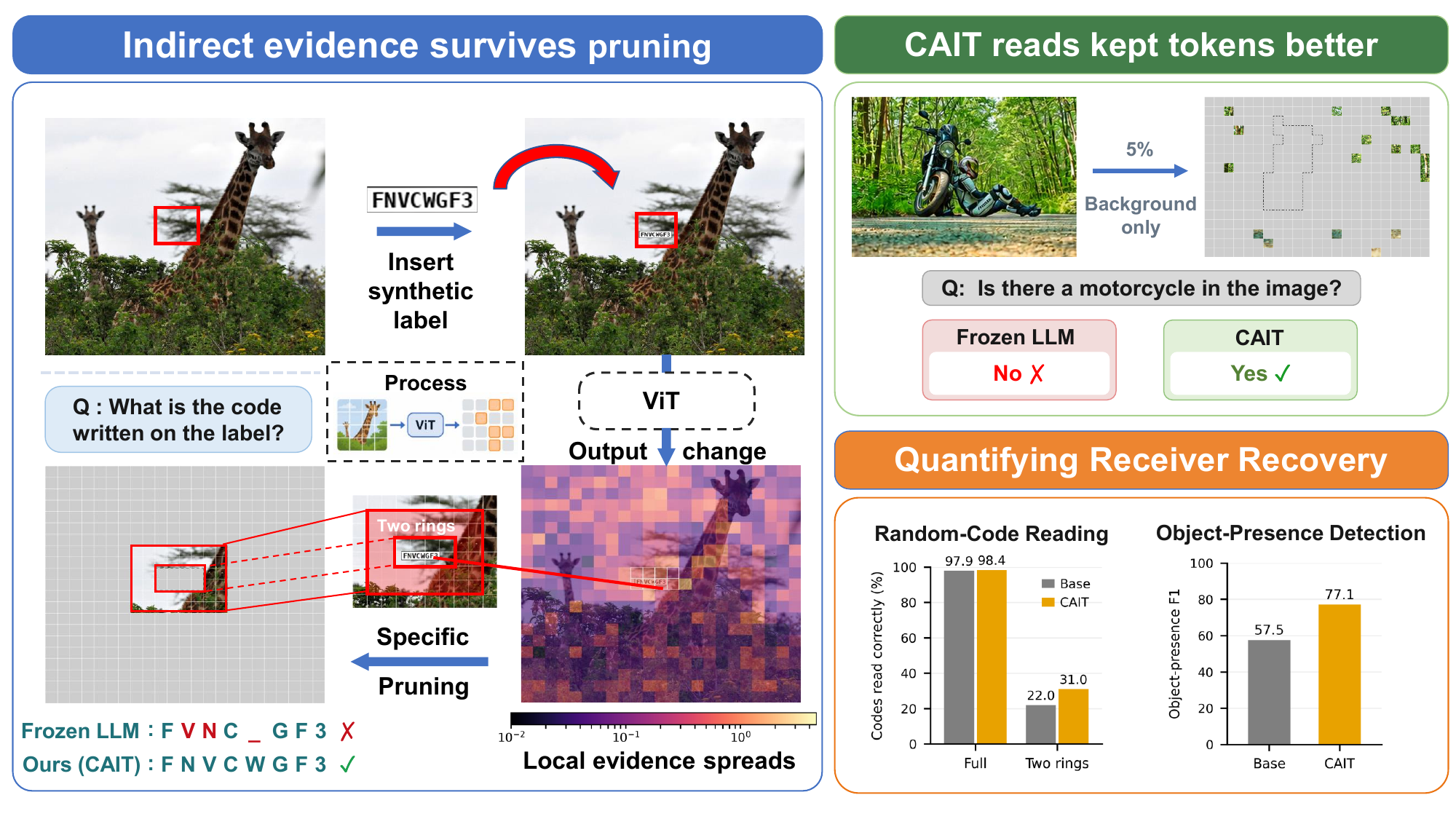}
  \caption{Completeness bias. The base receiver is labelled Frozen LLM or Base. Left: the heat map shows how much the output of each vision-encoder token changes when only the characters on the label are replaced, and the receiver reads the code from the two rings alone, which contain no label pixel. Bottom right: the two rings on 800 images with large-font labels, and F1 in the setting of the top right, with 266 present and 798 absent objects.}
  \label{fig:teaser}
\end{figure}

The language model that must answer from the kept tokens, which we call the receiver, is left unchanged.
Yet, to our knowledge, it was trained only on complete images, so a compressed view is an input it has never seen.
Training-free compression thus resembles post-training quantization: the perturbation arrives after training, and the network is not adapted to it.
In quantization, training under simulated quantization recovers much of this loss~\cite{jacob2018quantization}.
We ask how much of the loss under compression arises on the receiver side, what it is made of, and whether it can be recovered without changing full-token behavior.

We answer the first question with a controlled comparison.
We train the receiver once on simulated compressed views, with a 0.07\% LoRA adapter and the method introduced below, and then keep each compressor fixed and change only the receiver, so that for compressors acting before the language model both receivers see the same tokens.
On Qwen2.5-VL-7B, the trained receiver improves all nine training-free compressors we test at every budget from 5\% to 20\%, by 1.4 to 6.2 points of mean retention (\cref{tab:main}).
It also improves a learned compressor without retraining it, and it keeps every full-token score within 1.3\% of the base model.
A sizable part of the loss is thus not a matter of selection: it is shared across compressors and recoverable on the receiver side.

What is this part made of?
\Cref{sec:problem} traces it to what we call completeness bias: the receiver reads a compressed view as if it were complete.
Once the tokens that cover a region are removed, it reads only part of the indirect evidence that the vision encoder has mixed into other tokens, and it treats what it no longer sees as absent.
In \cref{fig:teaser}, the base receiver reads five of the eight characters of a random code from tokens that contain no pixel of its label, and it denies a motorcycle once none of its tokens is kept.

This diagnosis shapes our method, Compression-Aware Invariance Tuning (\method).
The receiver is trained so that its predictions on a randomly compressed view match its own frozen predictions on the full view, which counters both sides of completeness bias: read what survives, and stay as confident as the full input would allow.
Fine-tuning on ground-truth answers recovers most of the same gain under compression, but it changes full-token behavior: with the same data and simulator, it lowers one full-token benchmark by 5.5\%, against at most 1.1\% for \method, and shifts the receiver toward yes answers.
The frozen full-view teacher largely removes this trade-off.
The full view is a fixed point of its objective, so the objective itself penalizes any change of full-token behavior.
The compressed views come from a simulator that imitates no compressor and only varies how the kept tokens spread over the image, and the student sees them in deployment form, with pruned tokens deleted and positions kept.
One LoRA adapter, trained in about 11 hours on a single RTX 4090, serves every compressor and adds no inference cost once merged.

The gains are largest on text-heavy benchmarks, where the answer is a specific word or number in the image.
The transfer is zero-shot: nine of the ten compressors, including those that merge tokens or prune inside the language model, keep tokens by rules never used in training, and each of them improves at every budget.
The same recipe, without tuning, also improves LLaVA-OneVision-1.5-8B.
Analyses indicate that the trained receiver reads more of the indirect evidence and moves its decision criterion back toward the full-input value, without redistributing attention.

Our contributions are as follows.
\begin{itemize}[leftmargin=*,itemsep=1pt,topsep=2pt]
  \item We isolate the receiver-side share of the loss under visual token compression by holding the compressor fixed and changing only the receiver, and trace it to completeness bias, which shows as under-read indirect evidence and an over-conservative decision criterion.
  \item We propose \method, which trains one small adapter so that the receiver's predictions on simulated compressed views match its own frozen full-view predictions, at unchanged compressor, architecture and inference cost.
  \item We evaluate ten compressors, nine of them new to the receiver, on eight benchmarks, three budgets and two architectures. In ablations, labels or a self-teacher reach a similar or lower gain at several times the full-token cost, and a deployment-form student input adds further gain.
\end{itemize}

\section{Related Work}
\label{sec:related}

\paragraph{Visual token compression.}
Training-free compressors rank tokens by attention~\cite{chen2024fastv,yang2025visionzip,shang2025prumerge}, select diverse or covering subsets~\cite{alvar2025divprune,ling2026gots,fang2026prunesid,wen2025dart}, merge similar tokens~\cite{bolya2023tome}, or minimize an approximation error~\cite{ma2026apet}, and learned compressors train a scorer or a compression module~\cite{zhu2025visionselector,song2026evocomp,wang2026metacompress}.
Benchmarks report that rankings change across models and that pruning can fall below random selection~\cite{peng2025uniprunebench,wang2026worserandom}.
All of these methods treat the receiver as fixed; we keep the compressor fixed and study what the receiver contributes.

\paragraph{Inference-time corrections on the receiver side.}
Several methods correct how the receiver attends to a reduced input without training it.
PAI amplifies the attention to image tokens~\cite{liu2024pai}, and RESTORE and ERA rescale the attention logits of kept or merged tokens~\cite{cho2026restore,wang2026era}.
Other work recalibrates kept tokens or swaps them during decoding~\cite{li2026care,kim2026dstp}.
Our trained receiver does not appear to redistribute attention (\cref{sec:analysis}), which suggests that the two approaches address different parts of the loss.

\paragraph{Training the receiver under compression.}
Several systems train the language model together with their own compression~\cite{huang2025dynamicllava,cai2025m3,hu2025tokenflex,cappellazzo2025llamamtsk,deniz2026adsc,zhang2026rcp,dai2026uipress}, so their gains are tied to it.
EPIC trains under compression with a task loss and a consistency term whose teacher is the model itself on a milder compressed view~\cite{wen2025epic}.
Closest to our objective, Token-Budget Distillation trains a LoRA adapter for video models under one fixed compressor, with a task loss and distillation from the frozen base model on the full input~\cite{guo2026tbd}.
Unlike both, \method has the frozen base model on the full input as its only target, with no task loss, so the full view is a fixed point of the whole objective; a self-teacher or an added task loss costs more at full tokens in our experiments (\cref{sec:ablation,sec:supp_ablation,sec:supp_cemix}).
Its simulator randomizes compression instead of using a given compressor, which transfers to other compressors better than training on DivPrune alone, and we characterize what the recoverable loss consists of, with the selection held fixed.

\paragraph{Distillation of context.}
Context distillation~\cite{askell2021general,snell2022distilling,charakorn2026doctolora}, a form of knowledge distillation~\cite{hinton2015distilling}, uses one model as its own teacher with a context the student does not see, to internalize that context into the weights.
In multimodal models, on-policy self-distillation gives the teacher a privileged view of the same image, such as an evidence crop or a higher resolution~\cite{yuan2026visionopd,zhu2026rpopsd,tian2026vicur}.
\method has the same form but a different aim: the privileged view is simply the uncompressed input, the missing context changes with every input, and the goal is a receiver that behaves the same whichever subset survives.
Randomizing the simulated compression is close in spirit to domain randomization~\cite{tobin2017domain}.

\section{Motivation: Completeness Bias}
\label{sec:problem}
\label{sec:hypothesis}

Work on compression improves the compressor and keeps the receiver fixed, which treats the loss under compression as the evidence that the compressor removes.
We hypothesize that part of the loss arises instead from how the receiver reads the evidence that the compressor keeps: it reads a compressed view as if it were complete, a behavior we call completeness bias.

A vision encoder maps an image to visual tokens $Z = (z_1, \dots, z_N)$.
A compressor $C$ reduces them to a compressed visual input $Z_S$ with about $bN$ tokens for a budget $b$, by selecting a subset $S$ or by merging tokens.
A multimodal LLM, the receiver $\pbase$, then answers a question $q$ from $Z_S$.

\paragraph{Direct and indirect evidence.}
For a region of the image, such as an object or a word, we call the tokens that cover it its direct evidence.
The vision encoder also mixes information about the region into other tokens, which we call its indirect evidence.
A compressed view may keep the direct evidence of a region, keep only indirect evidence, or keep neither.
In complete inputs, two regularities always hold during training: every region has direct evidence among the tokens, and what has no direct evidence is absent.
Compression breaks both, and completeness bias means that the receiver still relies on them.
It predicts three behaviors, which we test on the base receiver alone: it reads kept direct evidence, reads only part of the indirect evidence, and takes a region whose direct evidence is gone to be absent.
A receiver without this bias would instead predict, for a compressed view, the full-view prediction averaged over the full inputs consistent with it, $\mathbb{E}_{Z \mid Z_S}\, \pbase(\cdot \mid Z, q)$, which reads whatever evidence survives and stays uncertain about what does not.

\paragraph{Kept direct evidence is read.}
To control which evidence reaches the receiver, we paste a label with a random code of four or eight characters into 800 COCO images and ask the receiver to read it.
The vision encoder runs on the labelled and on the original image, so each kept token can be taken with or without the information of the label.
With a large font, the tokens that cover the label, 3\% to 5\% of the image, yield 98.5\% correct codes, against 97.9\% with the whole image.

\paragraph{Indirect evidence is read only in part.}
With a small font, the label tokens are no longer enough: reading drops from 90.9\% with the whole image to 77.4\% with the label tokens only.
What is missing is not context: adding all other tokens, taken from the image without the label, gives 69.3\%.
Part of the code has left the label tokens.
The vision encoder spreads it widely: changing only the code changes the encoder output across the whole image (\cref{fig:teaser}, left), and the tokens around the label carry some of the code without containing any label pixel.
From one or two rings of such tokens, the base receiver reads 26.1\% and 32.9\% of the small-font codes and 11.9\% and 22.0\% of the large-font ones, while tokens from the image without the label, at random positions or at those of the first ring, yield no correct code.
The base receiver alone cannot show how much more of this evidence is readable; \cref{sec:analysis} shows that a trained receiver reads more from the same tokens.

\paragraph{Missing direct evidence is taken as absence.}
On POPE, which asks whether an object is present in an image, signal detection theory separates how well the receiver tells present from absent objects from how readily it answers yes.
With hit rate $H$ and false-alarm rate $F$, the sensitivity is $d' = z(H) - z(F)$ and the decision criterion is $c = -\tfrac{1}{2}\,[z(H) + z(F)]$, where $z$ is the inverse normal distribution function; a larger $c$ means more no answers at the same sensitivity.
On 266 COCO images from POPE, we ask about the largest object of each image and keep, at a 5\% budget, some of its tokens together with background tokens, which neither contain nor border any object; \cref{sec:supp_tokensets} describes all token sets.
The hit rate of the base receiver is 97.7\% with all tokens and 97.4\% with nine tokens of the object, no two of them adjacent, so kept direct evidence is read here as well.
It falls to 65.0\% when a single token of the object is kept and to 41.7\% when none is, as in the top right of \cref{fig:teaser}, while the false-alarm rate on 798 further questions about absent objects stays between 1.1\% and 2.5\%.
The receiver asks for at least as much evidence before it answers yes as with the complete input, and its criterion rises from $-0.01$ with all tokens to 0.92 and 1.23.
The lower sensitivity alone does not produce this rise: a receiver that kept its threshold on the likelihood ratio, $\ln\beta = c\,d'$, would have $c = \ln\beta / d'$ at any sensitivity, which stays near zero here.
On the 9,000 POPE questions of the main evaluation, a random 5\% of the tokens raises the criterion from 0.56 to 0.94, against 0.74 for such a receiver.
The base receiver behaves as if what it no longer sees were absent.
Such views are common: on 971 COCO images, random selection at a 5\% budget keeps no token that touches 24\% of the object categories in an image.

\begin{figure*}[t]
  \centering
  \includegraphics[width=\linewidth]{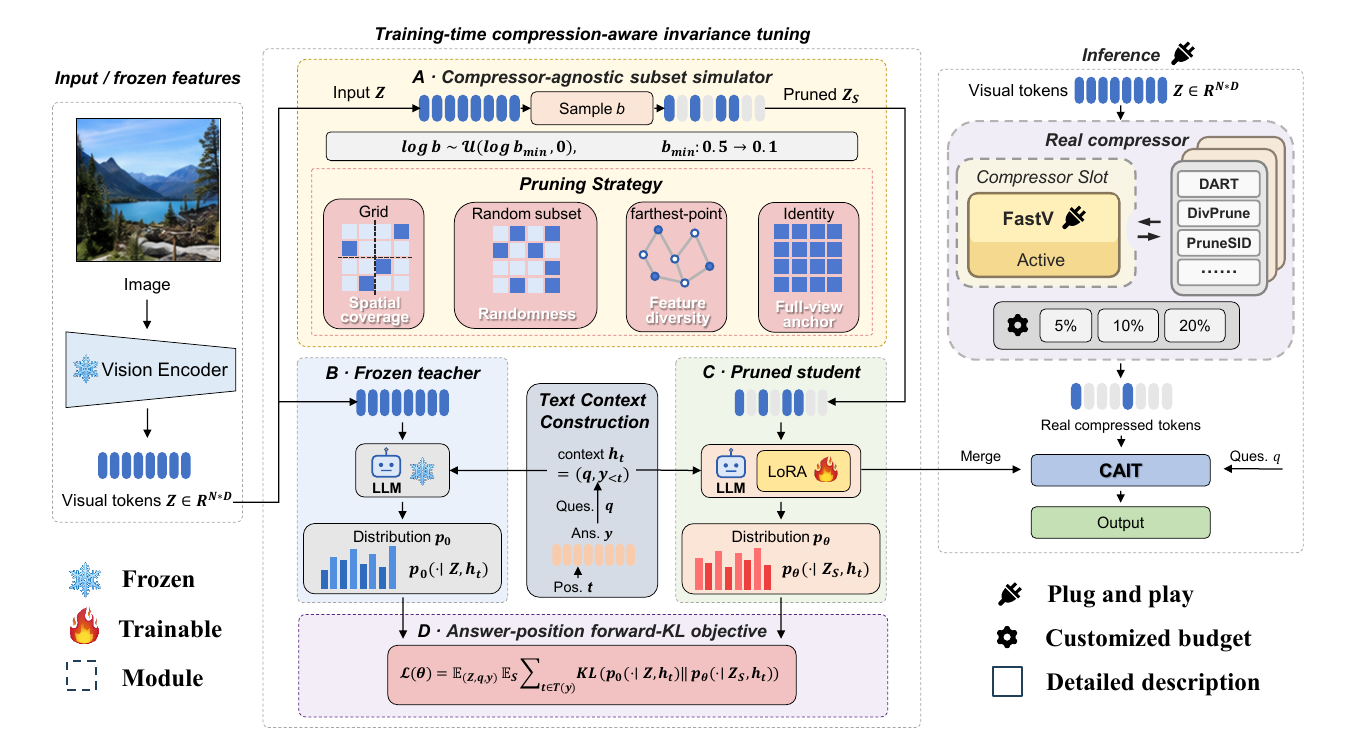}
  \caption{Overview of \method. Teacher and student are one network, with the adapter off and on, and share a single pass of the frozen vision encoder. Pruned tokens are deleted and the kept ones keep their positions, the input form that compressors placed before the language model produce. Training uses no deployed compressor, and the merged adapter adds no inference cost.}
  \label{fig:method}
\end{figure*}

\paragraph{Consequence.}
Completeness bias belongs to the receiver and not to a particular compressor.
A receiver without it should (i) lose less under any compressor and budget, (ii) gain most when little direct evidence survives and least when the compressor keeps it, and (iii) keep its full-token behavior, since on the full view the target above is the base prediction itself.
A frozen copy of the receiver that sees the full image supplies this target, and \cref{sec:method} turns it into a training objective.

\section{Method}
\label{sec:method}

\Cref{sec:problem} traces part of the loss under compression to completeness bias on the receiver side.
\method trains the receiver to read a compressed view the way the base model reads the full image; \cref{fig:method} summarizes the procedure.

\subsection{Objective}
\label{sec:objective}

Let $\pbase$ be the base receiver and $\ptheta$ the same receiver with a LoRA adapter $\theta$~\cite{hu2022lora} on the language model.
For visual tokens $Z$, a question $q$ and a response $y$, let $h_t = (q, y_{<t})$ be the text that precedes response token $t$.
We would like
\begin{equation}
  \ptheta(\cdot \mid Z_S, h_t) = \pbase(\cdot \mid Z, h_t)
  \label{eq:property}
\end{equation}
for every kept set $S$ that a compressor may produce, including the full set, where it asks that full-token behavior stay unchanged.

\Cref{eq:property} cannot hold exactly once $Z_S$ no longer determines the answer.
We therefore minimize the forward KL divergence from the full-view teacher to the compressed-view student,
\begin{equation}
  \begin{split}
  \mathcal{L}(\theta) = \mathbb{E}_{(Z,q,y)}\,\mathbb{E}_{S}
  \sum_{t \in T(y)} \KL\big(&\pbase(\cdot \mid Z, h_t) \\
  &\big\|\, \ptheta(\cdot \mid Z_S, h_t)\big),
  \end{split}
  \label{eq:loss}
\end{equation}
where $S$ is drawn by the simulator of \cref{sec:simulator} and $T(y)$ indexes the answer tokens.
Since $\mathbb{E}\,\KL(p \,\|\, r)$ is minimized over $r$ by $r = \mathbb{E}[p]$, \cref{eq:loss} is minimized over all predictors by
\begin{equation}
  p^{\star}(\cdot \mid Z_S, h_t) = \mathbb{E}_{Z \mid Z_S,\, h_t}\big[\pbase(\cdot \mid Z, h_t)\big],
  \label{eq:optimum}
\end{equation}
the teacher averaged over the full inputs consistent with the kept tokens, as in \cref{sec:problem}.
On a compressed view, it spreads its confidence over the answers that the missing evidence would decide.
A mode-seeking objective, such as the reverse KL or a hard pseudo-label, would instead commit to a single answer.

On the full view, $Z_S = Z$ and \cref{eq:optimum} reduces to $p^{\star} = \pbase$: the full input is a fixed point of \cref{eq:loss}, and the objective penalizes any change of full-token behavior without an added regularizer.
This is not a guarantee: \cref{eq:optimum} is an optimum over all predictors, whereas one low-rank adapter serves every view, so updates from compressed views can still move the full-view prediction; \cref{sec:fulltoken} measures how far it moves.
Two alternatives lack this property (\cref{sec:ablation}): with ground-truth labels the full-view optimum is the label distribution, and with a self-teacher the full-view term is zero for every $\theta$.

The teacher is the same network with the adapter switched off, run on the full input in evaluation mode and without gradients.
The loss uses no labels: the ground-truth response only serves as the teacher-forcing prefix and marks the answer positions $T(y)$.

\subsection{Randomized compression simulator}
\label{sec:simulator}

Deployed compressors differ in which tokens they keep, but the receiver sees only the result.
The simulator therefore imitates no particular compressor.
It covers the ways in which kept tokens can be spread over an image, with three stochastic generators and one anchor.
Each training sample draws a generator $g$ and a budget $b$,
\begin{equation}
  \begin{gathered}
  g \sim \mathrm{Cat}(\pi), \qquad \log b \sim \mathcal{U}\big[\log b_{\min},\, 0\big], \\
  S = G_g(Z, k), \qquad k = \max(1, \lfloor bN \rfloor),
  \end{gathered}
  \label{eq:simulator}
\end{equation}
with $\pi = (0.5, 0.2, 0.15, 0.15)$ over grid, random, farthest-point and identity views, and $b_{\min}$ decaying linearly from 0.5 to 0.1 over training.
Training thus never sees a budget below 10\%, and our 5\% setting tests extrapolation.

Random subsets have no structure.
Grid subsets lay a coarse grid over the image and keep one random token per cell, filling the cells row by row up to the budget.
Because the cells have integer size and are filled in row order, these views also leave out bands at the bottom and right of the image.
Farthest-point subsets grow from a random token by adding $\arg\max_{i \notin S} \min_{j \in S} \lVert z_i - z_j \rVert_2$, which spreads them over the feature space of the vision encoder.
The identity view keeps all tokens at every budget, so the full input, the fixed point of \cref{eq:loss}, is among the training views.
Every view is a subset of the original tokens, and no view merges tokens.

The student receives only the kept tokens.
Pruned tokens are deleted, and every kept token keeps its original multimodal rotary position~\cite{bai2025qwen25vl}.
Compressors acting before the language model produce inputs of this form.
Filling the pruned positions with zeros would keep the sequence length, but zero vectors are not neutral placeholders.
On such inputs the base model scores zero on POPE, TextVQA and DocVQA at a 5\% budget, with first tokens that are neither yes nor no and text answers that are not words.

\subsection{Implementation and deployment}
\label{sec:implementation}

The frozen vision encoder runs once per step, and the teacher and student passes share its output.
The language-model head is applied only at the answer positions, which keeps two vocabulary-sized logit tensors out of memory.
The adapter has rank 16 on the query and value projections of all language-model layers, which amounts to 5.05M parameters or 0.07\% of the model.
One epoch on 144K samples takes about 11 hours on a single RTX 4090.

At deployment the adapter is merged into the weights, so inference costs the same as with the base model.
The same adapter serves every compressor and budget, and since it changes full-token behavior little (\cref{sec:fulltoken}), the merged model also serves requests without compression.

\section{Experiments}
\label{sec:exp}

\Cref{sec:main,sec:llava} test prediction (i) of \cref{sec:hypothesis}, \cref{sec:analysis} tests (ii), \cref{sec:fulltoken} tests (iii), and \cref{sec:ablation} attributes the gain and its cost to the components of \method.

\begin{table*}[t]
\centering
\caption{One \method adapter under ten compressors on Qwen2.5-VL-7B. Each pair of rows differs only in the receiver, and no compressor is retrained. Red subscripts give the gain in mean retention $\E$, which is positive in all 30 settings.}
\label{tab:main}
\small
\setlength{\tabcolsep}{4.4pt}
\begin{tabular}{@{}l rrrrrrrr lll@{}}
\toprule
 & \multicolumn{8}{c}{Scores at a 5\% budget} & \multicolumn{3}{c}{$\E$ (\%)} \\
\cmidrule(lr){2-9}\cmidrule(l){10-12}
Compressor & POPE & MME & OCR & DocVQA & TextVQA & AI2D & MMMU & SciQA & 5\% & 10\% & 20\% \\
\midrule
Full tokens & 86.2 & 2342 & 838 & 94.3 & 82.8 & 93.6 & 50.8 & 87.3 & 100.0 & 100.0 & 100.0 \\
\midrule
\rowgroup{Selection before the LLM, training-free} \\
Random & 67.7 & 1855 & 294 & 25.5 & 35.1 & 66.2 & 43.8 & 78.6 & 63.7 & 71.5 & 82.3 \\
\quad + \method & \textbf{72.0} & \textbf{1932} & \textbf{366} & \textbf{35.7} & \textbf{42.3} & \textbf{69.9} & \textbf{45.6} & \textbf{79.0} & \textbf{69.2\redgain{+5.5}} & \textbf{77.7\redgain{+6.2}} & \textbf{86.8\redgain{+4.5}} \\
DivPrune~\cite{alvar2025divprune} & 70.1 & 1825 & 331 & 35.5 & 50.3 & 66.9 & 43.8 & 78.9 & 68.2 & 79.1 & 88.9 \\
\quad + \method & \textbf{75.8} & \textbf{1938} & \textbf{420} & \textbf{47.0} & \textbf{57.9} & \textbf{69.7} & \textbf{44.0} & \textbf{79.1} & \textbf{74.0\redgain{+5.8}} & \textbf{84.0\redgain{+4.9}} & \textbf{92.5\redgain{+3.6}} \\
PruneSID~\cite{fang2026prunesid} & 70.4 & 1852 & 286 & 23.5 & 33.4 & 65.5 & 43.4 & 77.4 & 63.0 & 74.7 & 84.3 \\
\quad + \method & \textbf{73.8} & \textbf{1876} & \textbf{316} & \textbf{29.2} & \textbf{38.1} & \textbf{67.4} & \textbf{45.3} & \textbf{79.1} & \textbf{66.5\redgain{+3.5}} & \textbf{78.2\redgain{+3.5}} & \textbf{87.4\redgain{+3.1}} \\
GOTS~\cite{ling2026gots} & 76.3 & 2002 & 477 & 48.0 & 67.7 & 70.3 & 44.6 & 80.6 & 77.3 & 86.5 & 93.6 \\
\quad + \method & \textbf{79.0} & \textbf{2063} & \textbf{506} & \textbf{55.4} & \textbf{70.5} & \textbf{73.3} & \textbf{45.2} & \textbf{79.8} & \textbf{80.4\redgain{+3.1}} & \textbf{88.7\redgain{+2.2}} & \textbf{95.3\redgain{+1.7}} \\
VisionZip~\cite{yang2025visionzip} & 70.5 & 1820 & 303 & 23.4 & 33.1 & 67.5 & 43.3 & 78.1 & 63.4 & 75.7 & 88.3 \\
\quad + \method & \textbf{73.3} & \textbf{1877} & \textbf{367} & \textbf{32.1} & \textbf{40.1} & \textbf{69.5} & \textbf{44.9} & \textbf{79.3} & \textbf{68.1\redgain{+4.7}} & \textbf{79.4\redgain{+3.7}} & \textbf{90.4\redgain{+2.1}} \\
PruMerge+~\cite{shang2025prumerge} & 68.2 & 1743 & 192 & 31.5 & 46.1 & 67.6 & 43.0 & 80.6 & 64.3 & 73.9 & 84.3 \\
\quad + \method & \textbf{71.2} & \textbf{1812} & \textbf{288} & \textbf{37.5} & \textbf{50.1} & \textbf{69.9} & \textbf{43.3} & \textbf{81.4} & \textbf{68.5\redgain{+4.2}} & \textbf{78.2\redgain{+4.3}} & \textbf{87.4\redgain{+3.1}} \\
\midrule
\rowgroup{Selection before the LLM, learned} \\
VisionSelector~\cite{zhu2025visionselector} & 72.0 & 1899 & 509 & 58.3 & 67.6 & 75.5 & 44.4 & 82.3 & 78.9 & 89.0 & 96.3 \\
\quad + \method & \textbf{73.5} & \textbf{1997} & \textbf{543} & \textbf{63.1} & \textbf{70.5} & \textbf{78.3} & \textbf{46.0} & \textbf{81.8} & \textbf{81.9\redgain{+3.0}} & \textbf{91.2\redgain{+2.2}} & \textbf{97.0\redgain{+0.7}} \\
\midrule
\rowgroup{Selection inside the LLM, training-free} \\
FastV~\cite{chen2024fastv} & 50.6 & 1691 & 317 & 42.6 & 58.6 & 71.2 & 44.9 & 80.6 & 67.7 & 78.1 & 88.2 \\
\quad + \method & \textbf{60.1} & \textbf{1827} & \textbf{373} & \textbf{46.0} & \textbf{61.9} & \textbf{72.5} & \textbf{47.0} & \textbf{81.6} & \textbf{72.4\redgain{+4.7}} & \textbf{81.9\redgain{+3.8}} & \textbf{90.0\redgain{+1.8}} \\
DART~\cite{wen2025dart} & 64.0 & 1781 & 312 & 23.2 & 41.5 & 65.5 & 45.6 & 78.2 & 63.9 & 71.8 & 80.9 \\
\quad + \method & \textbf{68.6} & \textbf{1924} & \textbf{367} & \textbf{28.6} & \textbf{45.5} & \textbf{67.5} & \textbf{46.0} & \textbf{79.7} & \textbf{68.1\redgain{+4.2}} & \textbf{75.2\redgain{+3.4}} & \textbf{83.4\redgain{+2.5}} \\
ApET~\cite{ma2026apet} & 75.0 & 1887 & 255 & 29.5 & 42.2 & 68.4 & 45.1 & 80.1 & 66.8 & 77.3 & 90.1 \\
\quad + \method & \textbf{77.0} & \textbf{1975} & \textbf{348} & \textbf{39.9} & \textbf{49.1} & \textbf{70.4} & \textbf{46.4} & \textbf{81.7} & \textbf{72.1\redgain{+5.3}} & \textbf{82.5\redgain{+5.2}} & \textbf{91.5\redgain{+1.4}} \\
\bottomrule
\end{tabular}
\end{table*}

\subsection{Setup}
\label{sec:setup}

\paragraph{Models and data.}
The main receiver is Qwen2.5-VL-7B-Instruct~\cite{bai2025qwen25vl}, and LLaVA-OneVision-1.5-8B~\cite{an2025llavaonevision15} serves as a second architecture with a different vision encoder and language model.
\method trains on the data used for VisionSelector~\cite{zhu2025visionselector}, namely ChartQA~\cite{masry2022chartqa}, a 10\% subset of COCO-based instructions~\cite{lin2014coco} and OCR-VQA~\cite{mishra2019ocrvqa}, 144K samples in total, with at most 64 visual tokens per image.

\paragraph{Evaluation.}
We evaluate on POPE~\cite{li2023pope}, MME~\cite{fu2025mme}, OCRBench~\cite{liu2024ocrbench}, DocVQA~\cite{mathew2021docvqa}, TextVQA~\cite{singh2019textvqa}, AI2D~\cite{kembhavi2016ai2d}, MMMU~\cite{yue2024mmmu} and ScienceQA~\cite{lu2022scienceqa} with LMMs-Eval~\cite{zhang2025lmmseval} and greedy decoding.
Images keep their native resolution of 256 to 2,048 visual tokens, four to thirty-two times the largest training input, and a budget of 5\%, 10\% or 20\% keeps that fraction of the visual tokens of each image.

\paragraph{Metrics.}
\label{sec:metric}
For a receiver $p$, a compressor $C$ and a budget $b$, the mean retention over the $K$ benchmarks with scores $s_k$ is $\E = \tfrac{100}{K}\sum_{k} s_k(C, b; p) / s_k(\text{full}; \pbase)$, always relative to the full-token base receiver, and the capability $\Pfac$ is the same quantity for $p$ with full tokens.
Since an average $\Pfac$ can hide a large loss on a single benchmark, the ablations also report the largest full-token drop in percent of the base score.

\paragraph{Compressors.}
We test the ten compressors of \cref{tab:main} with the settings of their original papers.
For the five deterministic training-free compressors that act before the language model and for the released VisionSelector, both receivers see exactly the same tokens, so any difference is due to the receiver alone.
Random selection draws its subsets from the same distribution for both receivers, and for the three compressors that prune inside the language model the adapter can also change which tokens are pruned.

\subsection{Main results}
\label{sec:main}

\begin{figure}[t]
  \centering
  \includegraphics[width=0.84\linewidth]{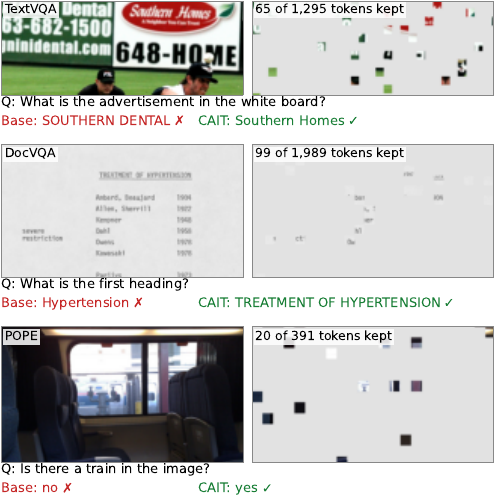}
  \caption{Same kept tokens, two receivers. DivPrune selects the tokens at a 5\% budget, and dropped tokens are shown in gray. The DivPrune rows of \cref{tab:main} give the scores on the full benchmarks.}
  \label{fig:examples}
\end{figure}

In \cref{tab:main}, \method raises mean retention for every training-free compressor at every budget.
The six compressors that select before the language model, where the comparison isolates the receiver, gain 3.9 points on average, and the released VisionSelector also gains at every budget without being retrained.

These results measure zero-shot transfer.
Random selection draws its subsets in the same way as one of the simulator's generators, but each of the other nine compressors keeps tokens by its own rule, none of which is used in training.
Some also differ from the training views in kind: VisionZip, PruMerge+ and ApET fold the features of dropped tokens into kept ones, and FastV, DART and ApET prune inside the language model, whereas training only deletes tokens before it.
The three merging compressors gain 3.8 points on average, the same as the six training-free compressors that only select.
One adapter thus recovers part of the loss under compressors it never saw, as expected if this part belongs to the receiver, not to a compressor.

Selection remains the larger factor, since GOTS stays far above random selection with either receiver, but the two improvements are complementary: at the 5\% budget, GOTS with the \method receiver surpasses VisionSelector with the base receiver.
\method also changes the ranking of the training-free compressors in 23 of 24 benchmark and budget pairs, while the best by mean retention stays the same, so comparisons should name the receiver.

\subsection{Where the gain comes from}
\label{sec:analysis}

\begin{figure}[t]
  \centering
  \includegraphics[width=\linewidth]{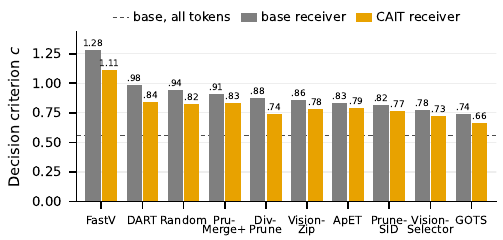}
  \caption{Decision criterion on the 9,000 POPE questions at a 5\% budget. \method lowers $c$ under all ten compressors and stays above the full-token value.}
  \label{fig:criterion}
\end{figure}

Prediction (ii) expects the largest gain where the least direct evidence survives, and three patterns of \cref{tab:main} agree with it.
The mean gain is 4.6, 4.1 and 2.6 points at the 5\%, 10\% and 20\% budgets, so it grows as compression becomes more aggressive.
It is largest on text-heavy benchmarks: at the 5\% budget and averaged over the nine training-free compressors, retention rises by 8.1 points on DocVQA, 7.7 on OCRBench and 6.4 on TextVQA, whose answers are specific words and numbers in a small part of the image and cannot be guessed from the question (\cref{fig:examples}).
And it is smallest under the two strongest compressors: at the 5\% and 10\% budgets, GOTS and the learned VisionSelector gain least of the ten, while random selection has one of the largest gains, since a selection that keeps more direct evidence leaves less for the receiver to recover.
Among the other compressors, the gain does not follow retention with the base receiver.

The POPE questions and label codes of \cref{sec:hypothesis} vary the direct evidence itself at a 5\% budget (\cref{fig:teaser}, bottom right).
With no token of the asked object kept, \method raises the hit rate from 41.7\% to 66.9\%; with one isolated object token, from 65.0\% to 77.1\%; with nine object tokens, by at most 1.9 points, and false alarms stay at or below 2.5\%.
From one and two rings around a deleted label, \method reads 5.8 and 9.0 more codes per hundred in the large font and 5.0 and 7.4 more in the small font, while tokens from the image without the label still yield no correct code: the additional codes are read, not guessed.
Random selection at a 5\% budget shows this too: \method gains 9.4 points on POPE and 13.0 on TextVQA when no kept token touches the evidence, against 3.1 to 4.9 otherwise (\cref{sec:supp_natural}).

Both symptoms of \cref{sec:hypothesis} shrink.
When no token of the object remains, discrimination itself improves: $d'$ rises by 0.38, with a 95\% interval of 0.14 to 0.57, so more of the indirect evidence is read, and the criterion falls from 1.23 to 0.78.
The over-conservative criterion appears under every compressor (\cref{fig:criterion}), while the false-alarm rate of the base receiver stays between 1.6\% and 3.9\%.
Part of its rise follows from the lower sensitivity alone, but under all ten it exceeds $\ln\beta / d'$, the criterion of a receiver that keeps its full-token threshold on the likelihood ratio, by 0.03 to 0.43.
\method removes 15\% to 90\% of this excess under the training-free compressors and all of it under VisionSelector, while $d'$ changes by at most 0.08, except under FastV, where the adapter also changes which tokens are pruned and $d'$ rises by 0.16.
The criterion moves toward its full-input value without passing it and stays at 0.55 with all tokens, unlike the yes bias that cross-entropy training adds at full tokens (\cref{sec:fulltoken}).
The bias is reduced, not removed: from two rings, the trained receiver still reads fewer than half of the codes.
Nor do the gaps that deleted tokens leave in the positions explain the loss: renumbering the kept tokens without gaps changes the base receiver by $-0.6$ to $+0.7$ points at a 5\% budget, whereas \method gains 3.1 to 12.7 points on the same tokens (\cref{sec:supp_positions}).

\paragraph{What changes inside the receiver.}
Linear probes on the visual tokens differ by at most 0.008 between the two receivers, and the share of attention that the answer position pays to the kept visual tokens moves by at most 0.024, whereas probes at the answer position, with only context tokens kept, improve by 0.044 on natural images and 0.020 on text images.
Isolating an object token raises its attention relative to the background 2.2 to 2.6 times in late layers, for both receivers.
\method thus mainly changes how much of the remaining evidence reaches the answer and does not appear to redistribute attention (\cref{sec:supp_inside}).

\subsection{Full-token behavior}
\label{sec:fulltoken}

\begin{table}[t]
\centering
\caption{Full-token scores on Qwen2.5-VL-7B. The trained receivers share the data and the simulator. Yes is the rate of yes answers on MME. Only \method keeps every score within 1.3\% of the base model.}
\label{tab:fulltoken}
\setlength{\tabcolsep}{2.4pt}
\resizebox{\linewidth}{!}{%
\begin{tabular}{@{}l rrrrrrrr rr@{}}
\toprule
Receiver & POPE & MME & OCR & Doc & Text & AI2D & MMMU & SciQA & $\Pfac$ & Yes \\
\midrule
Base model & 86.2 & 2342 & 838 & 94.3 & 82.8 & 93.6 & 50.8 & 87.3 & 100.0 & 49.5 \\
\midrule
Labels, cross-entropy & 87.3 & 2214 & 843 & 94.4 & 82.9 & 94.0 & 52.8 & 87.7 & 100.2 & 57.2 \\
\method & 86.4 & 2317 & 838 & 94.4 & 82.8 & 93.7 & 51.4 & 87.3 & 100.1 & 50.5 \\
\bottomrule
\end{tabular}}
\end{table}

A receiver that improves under compression should not change when nothing is compressed.
With all tokens, \method keeps every benchmark within $-1.1\%$ and $+1.3\%$ of the base model (\cref{tab:fulltoken}), and its largest drop, on MME, barely moves the rate of yes answers.
The gain under compression is therefore not knowledge added by training: the only target is the base model's own full-view prediction, and with all tokens the trained receiver scores as the base model does.

With the same data and simulator, cross-entropy on the ground-truth answers reaches a similar $\Pfac$, which hides a drop of 5.5\% on MME behind gains on MMMU and POPE, and it shifts the receiver toward yes answers.

\subsection{A second architecture}
\label{sec:llava}

\begin{table}[t]
\centering
\caption{Mean retention $\E$ on LLaVA-OneVision-1.5-8B; the last row gives $\Pfac$.}
\label{tab:llava}
\small
\setlength{\tabcolsep}{5pt}
\begin{tabular}{@{}l lll@{}}
\toprule
Compressor & 5\% & 10\% & 20\% \\
\midrule
DivPrune & 69.5 & 77.6 & 86.4 \\
\quad + \method & \textbf{71.7\redgain{+2.2}} & \textbf{79.4\redgain{+1.8}} & \textbf{87.8\redgain{+1.4}} \\
Random & 59.3 & 65.7 & 73.7 \\
\quad + \method & \textbf{61.7\redgain{+2.4}} & \textbf{68.4\redgain{+2.7}} & \textbf{76.3\redgain{+2.6}} \\
FastV & 63.0 & 70.4 & 79.8 \\
\quad + \method & \textbf{63.7\redgain{+0.7}} & \textbf{71.6\redgain{+1.2}} & \textbf{80.4\redgain{+0.6}} \\
\midrule
Full tokens + \method & \multicolumn{3}{c}{99.3} \\
\bottomrule
\end{tabular}
\end{table}

We train \method on LLaVA-OneVision-1.5-8B with the same data and hyperparameters and without any tuning.
All nine settings of \cref{tab:llava} improve, and every full-token score stays within 1.8\% of the base model.
The gains are smaller than on Qwen2.5-VL-7B, although the base LLaVA receiver loses more under compression on average.

\subsection{Ablations}
\label{sec:ablation}

\Cref{tab:ablation} changes one component at a time, against \method in its upper block and, in its lower block, against a zero-filled version of \method whose simulator also draws subsets that imitate an importance score.
Three training seeds of \method differ by at most 0.38 points in a single setting, and we read differences below about 0.6 points in one setting as noise.

\paragraph{The frozen teacher keeps the full-token cost low.}
Cross-entropy on ground-truth answers keeps 82\% to 90\% of the gain under compression with deleted inputs and all of it with zero-filled ones, but its largest full-token drop is about five times as large in both blocks.
The reverse KL and argmax pseudo-labels from the frozen teacher also match the forward KL under compression at a larger full-token drop, whereas a self-teacher on a milder view, which has no fixed point, loses under compression and at full tokens.

\paragraph{Randomization matters more than realism.}
DivPrune shares a max-min rule with the farthest-point generator, yet training on DivPrune alone lowers retention in both blocks.
With deleted inputs it gains nothing even on DivPrune itself, where it stays within 0.4 points of the simulator, and trails by 0.4 to 1.6 points under random selection and FastV.
Removing the grid and farthest-point subsets also lowers retention, while removing random subsets or the identity view only raises the largest full-token drop.
A grid generator that leaves out no bands loses 0.24 points, most of them on POPE, where it is lower in all nine settings and the criterion comes down less: views that lack whole regions seem to teach that unseen is not absent.
Adding the importance-imitating subsets to \method leaves retention unchanged, so its simulator omits them.

\paragraph{The student must see the deployed input.}
Zero-filling the pruned positions instead of deleting them lowers retention in all nine settings.
Adapter structure matters less: one expert per generator with a learned router does not help.

\section{Conclusion}
\label{sec:conclusion}

\begin{table}[t]
\centering
\caption{Ablations on Qwen2.5-VL-7B. Changes in $\E$ are against the first row of each block, over DivPrune, random selection and FastV at the three budgets; \cref{tab:supp_ablation_pc} lists them per compressor.}
\label{tab:ablation}
\small
\setlength{\tabcolsep}{2pt}
\begin{tabular}{@{}l rr rr@{}}
\toprule
Variant & $\Delta\E$ & $\Delta\E_{5\%}$ & $\Pfac$ & Drop \\
\midrule
\multicolumn{5}{@{}l}{\textit{Deleted student inputs}} \\
\method & 0.00 & 0.00 & 100.1 & $-$1.1 \\
\quad second training seed & 0.00 & $+$0.08 & 100.1 & $-$1.1 \\
\quad third training seed & $-$0.06 & $-$0.06 & 100.2 & $-$0.7 \\
Labels, cross-entropy & $-$0.58 & $-$0.55 & 100.2 & $-$5.5 \\
Trained on DivPrune only & $-$0.72 & $-$0.86 & 100.1 & $-$0.6 \\
Grid without left-out bands & $-$0.24 & $-$0.32 & 100.1 & $-$0.9 \\
Importance-imitating subsets added & 0.00 & $+$0.10 & 100.2 & $-$0.7 \\
\quad and pruned tokens zero-filled & $-$1.10 & $-$1.29 & 100.3 & $-$1.2 \\
\midrule
\multicolumn{5}{@{}l}{\textit{Zero-filled student inputs}} \\
\method, zero-filled inputs & 0.00 & 0.00 & 100.2 & $-$1.1 \\
\quad second training seed & $-$0.08 & $+$0.13 & 100.1 & $-$0.9 \\
Labels, cross-entropy & $+$0.01 & $+$0.35 & 100.0 & $-$5.8 \\
Self-teacher on a milder view & $-$1.55 & $-$0.63 & 98.0 & $-$6.1 \\
Frozen teacher, reverse KL & $+$0.07 & $+$0.11 & 100.1 & $-$2.2 \\
Frozen teacher, argmax labels & $-$0.18 & $-$0.04 & 100.5 & $-$1.4 \\
Trained on DivPrune only & $-$1.29 & $-$1.43 & 100.1 & $-$1.5 \\
No grid or farthest-point subsets & $-$0.70 & $-$0.78 & 100.3 & $-$1.1 \\
No random subsets & $+$0.06 & $+$0.20 & 100.0 & $-$1.9 \\
No identity view & $+$0.12 & $+$0.33 & 100.1 & $-$1.7 \\
One expert per generator, routed & $-$0.11 & $-$0.15 & 100.2 & $-$1.1 \\
\bottomrule
\end{tabular}
\end{table}

The receiver contributes a share of the loss under visual token compression that is common to compressors and can be trained away.
We traced it to completeness bias: the frozen receiver reads a compressed view as if it were complete, so it reads only part of the indirect evidence and answers too cautiously.
\method recovers this share with one small adapter that matches the frozen model's full-view predictions, stays within 1.3\% of the base model at full tokens and serves any compressor and budget.
Better compressors and better receivers are complementary, and the receiver should be named when compressors are compared.

\paragraph{Limitations.}
Each ablation and the LLaVA run use one training seed.
The gains on LLaVA-OneVision-1.5-8B are smaller than on Qwen2.5-VL-7B, and the 5\% results extrapolate below the smallest training budget of 10\%.
The student is supervised on reference responses by teacher forcing, and our benchmarks ask for short answers; long answers may need supervision on the student's own outputs~\cite{yuan2026visionopd,zhu2026rpopsd,tian2026vicur}.
We evaluate images only, and some analyses use synthetic labels and linear probes.

\section*{LLM Usage Statement}
We used ChatGPT (OpenAI) and Claude (Anthropic).
For the text, the related work and its citations, the design and analysis of the experiments, the figures, and the research ideas, hypotheses and claims, these tools only edited or refined content that the authors had produced.
They generated part of the code for training, evaluation and analysis, and the synthetic data of our controlled experiments, such as the pasted labels of \cref{sec:problem}; the authors reviewed, edited and approved this code and data and checked their outputs.
We also gave the full manuscript to both tools for reviewer-style feedback.
The authors take full responsibility for all content of this paper.

{
    \small
    \bibliographystyle{ieeenat_fullname}
    \bibliography{references}
}

\clearpage
\appendix
\crefalias{section}{appendix}
\raggedbottom
\renewcommand{\topfraction}{0.9}
\renewcommand{\dbltopfraction}{0.9}
\renewcommand{\textfraction}{0.07}
\renewcommand{\floatpagefraction}{0.8}
\renewcommand{\dblfloatpagefraction}{0.8}
\setcounter{topnumber}{3}
\setcounter{dbltopnumber}{2}

\section*{Appendix}

\section{Experimental details}
\label{sec:supp_setup}

\paragraph{Training.}
Training images are limited to 50,176 pixels, which is at most 64 visual tokens per image.
We train for one epoch on the 144K samples, 2,258 steps with a batch size of 64, with a learning rate of $2\times10^{-5}$, a cosine schedule with 3\% warm-up and no weight decay.
Each configuration is trained once, except for the final configuration, trained with three seeds (\cref{sec:supp_seeds}), and its zero-filled version in the ablation table, trained with two.
The LoRA adapter has rank 16, a scaling factor of 32 and a dropout of 0.05 on the query and value projections of the language model.
The optimizer is AdamW, a batch of 64 is accumulated from micro-batches of two samples, and the model runs in bfloat16 with the adapter weights kept in single precision.
The training conversations can have several turns, and the answer positions $T(y)$ are the response tokens of all turns.

\paragraph{Simulator.}
The generators act on the visual tokens that enter the language model, after the $2\times2$ merge of the vision encoder, and keep $k = \max(1, \lfloor bN \rfloor)$ of them.
For an image with $h \times w$ such tokens, the grid generator lays out $n \times n$ cells of $\lfloor h/n \rfloor \times \lfloor w/n \rfloor$ tokens with $n = \lceil \sqrt{k} \rceil$, draws one token uniformly in each cell and keeps those of the first $k$ cells in row-major order.
The rows and columns beyond the last cell and the cells after the $k$-th one form the left-out bands.
The random generator draws $k$ tokens uniformly without replacement, and the farthest-point generator uses the Euclidean distance between the token features.
The identity view keeps all tokens whatever budget is drawn.
One generator and one budget are drawn per micro-batch; the random and farthest-point generators draw from the tokens of both images together, and the grid generator splits $k$ between them in proportion to their numbers of tokens.

\paragraph{Compressors.}
We test ten compressors and change only their budget.
Six training-free methods select or merge tokens before the language model: random selection, DivPrune~\cite{alvar2025divprune}, PruneSID~\cite{fang2026prunesid}, GOTS~\cite{ling2026gots}, VisionZip~\cite{yang2025visionzip} and PruMerge+~\cite{shang2025prumerge}.
VisionSelector~\cite{zhu2025visionselector} is a learned selector, used as released and not retrained.
FastV~\cite{chen2024fastv}, DART~\cite{wen2025dart} and ApET~\cite{ma2026apet} prune inside the language model.
Random selection keeps $\max(1, \lfloor bN \rfloor)$ tokens drawn uniformly.
DivPrune, PruneSID and GOTS select from the token features of the vision encoder; PruneSID keeps at least 16 tokens, and the selection of GOTS runs in single precision.
VisionZip keeps merged contextual tokens for 5\% of the visual tokens and spends the rest of the budget on dominant tokens, ranked by the attention they receive in the last layer of the vision encoder, so at the 5\% budget all of its tokens are contextual ones.
PruMerge+ keeps the tokens whose values of the same attention are outliers, up to the budget, fills the rest of the budget with evenly spaced tokens and merges the dropped tokens into the kept ones.
VisionSelector keeps the tokens with the highest scores of its released scorer.
FastV and DART prune after the second layer of the language model, FastV by the attention that the visual tokens receive in that layer and DART with four visual and four text pivot tokens.
ApET keeps three times the budget at the output of the vision encoder and a third of these tokens after layer 14 of the language model, with ten basis tokens.
For the five deterministic training-free methods and VisionSelector, the base receiver and the \method receiver see exactly the same tokens, so any difference is due to the receiver alone; with VisionZip and PruMerge+, these are the same merged tokens.
Random selection draws its subsets from the same distribution for both receivers.
For the three methods that prune inside the language model, the adapter can also change which tokens are pruned.

\paragraph{Evaluation.}
Images keep their native resolution between 256 and 2,048 visual tokens, which is four to thirty-two times the largest training input, and budgets of 5\%, 10\% and 20\% keep that fraction of the visual tokens of each image.
Training never sees a budget below 10\%, so the 5\% budget and the test resolutions both lie outside the training range.
The scores in all tables are the F1 score on the 9,000 questions of POPE, the sum of the perception and cognition scores of MME, the OCRBench score out of 1,000, ANLS on the validation set of DocVQA, the accuracy on the validation sets of TextVQA and MMMU, and the accuracy on AI2D and on the questions of ScienceQA that have an image.
All of them are computed by LMMs-Eval with its default prompts, and the retention of a benchmark is its score divided by the score of the base receiver with all tokens.

\section{Further results of the main evaluation}
\label{sec:supp_main}

\begin{figure*}[t]
  \centering
  \includegraphics[width=\linewidth]{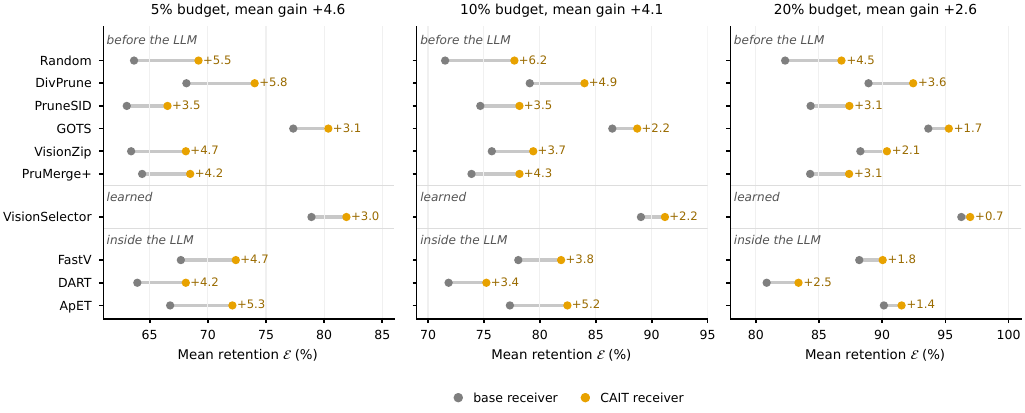}
  \caption{Mean retention $\E$ of the base and the \method receiver on Qwen2.5-VL-7B under the ten compressors of \cref{tab:main}. Numbers give the gain, and panel titles its mean over the nine training-free compressors.}
  \label{fig:supp_dumbbell}
\end{figure*}

\paragraph{All budgets.}
\Cref{tab:main} lists all scores at a 5\% budget and mean retention at all three budgets.
\Cref{tab:supp_main_10,tab:supp_main_20} list all scores at 10\% and 20\%, and \cref{fig:supp_dumbbell} plots mean retention.
For the nine training-free compressors, \method raises $\E$ in all 27 settings, by 1.4 to 6.2 points, and on average by 4.6, 4.1 and 2.6 points at the 5\%, 10\% and 20\% budgets.
For VisionSelector, used as released, the gains are 3.0, 2.2 and 0.7 points.

\paragraph{Per benchmark.}
Of the 240 scores of the ten compressors at the three budgets, in \cref{tab:main,tab:supp_main_10,tab:supp_main_20}, 224 rise, one is unchanged and 15 fall.
All decreases are on MMMU, ScienceQA and MME; the largest relative one is 1.2 points on MMMU under PruneSID at 10\%, 2.4\% of the full-token score.
ScienceQA gains least on average over the three budgets, and MMMU and MME are the two benchmarks on which the three training seeds of \method differ most, with standard deviations of 0.55\% and 0.38\% of the full-token score per setting.
Measured in percent of the full-token score, text-heavy benchmarks gain most: averaged over the nine training-free compressors, OCRBench, DocVQA and TextVQA gain 7.7\%, 8.1\% and 6.4\% at 5\%, 7.7\%, 8.3\% and 5.7\% at 10\%, and 5.6\%, 5.6\% and 3.6\% at 20\%.
The gains on POPE and MME shrink faster with the budget, from 4.9\% and 3.6\% at 5\% to 1.2\% and 0.2\% at 20\%.

\begin{table*}[t]
\centering
\caption{Signal detection on the 9,000 POPE questions at a 5\% budget, the data of \cref{fig:criterion}: hit rate $H$ and false-alarm rate $F$ in percent, sensitivity $d'$, criterion $c$, and the excess of $c$ over the criterion of a receiver that keeps the full-token threshold on the likelihood ratio. B is the base receiver and C is \method.}
\label{tab:supp_criterion}
\small
\setlength{\tabcolsep}{5pt}
\begin{tabular}{@{}l rr rr rr rr rr@{}}
\toprule
 & \multicolumn{2}{c}{$H$} & \multicolumn{2}{c}{$F$} & \multicolumn{2}{c}{$d'$} & \multicolumn{2}{c}{$c$} & \multicolumn{2}{c}{Excess} \\
\cmidrule(lr){2-3}\cmidrule(lr){4-5}\cmidrule(lr){6-7}\cmidrule(lr){8-9}\cmidrule(l){10-11}
Compressor & B & C & B & C & B & C & B & C & B & C \\
\midrule
Full tokens & 77.9 & 78.3 & 3.0 & 3.0 & 2.65 & 2.66 & 0.56 & 0.55 & 0.00 & $-$0.01 \\
\midrule
Random & 52.5 & 58.0 & 2.6 & 3.2 & 2.01 & 2.05 & 0.94 & 0.82 & $+$0.21 & $+$0.10 \\
DivPrune & 56.4 & 63.1 & 2.7 & 3.4 & 2.08 & 2.16 & 0.88 & 0.74 & $+$0.17 & $+$0.06 \\
PruneSID & 57.4 & 60.5 & 3.4 & 3.6 & 2.01 & 2.07 & 0.82 & 0.77 & $+$0.09 & $+$0.05 \\
GOTS & 63.8 & 67.7 & 3.4 & 3.7 & 2.18 & 2.25 & 0.74 & 0.66 & $+$0.06 & $+$0.01 \\
VisionZip & 56.1 & 59.8 & 3.1 & 3.5 & 2.03 & 2.07 & 0.86 & 0.78 & $+$0.13 & $+$0.07 \\
PruMerge+ & 53.2 & 57.1 & 2.9 & 3.3 & 1.98 & 2.02 & 0.91 & 0.83 & $+$0.16 & $+$0.10 \\
VisionSelector & 58.5 & 60.6 & 3.9 & 4.3 & 1.98 & 1.99 & 0.78 & 0.73 & $+$0.03 & $-$0.02 \\
FastV & 34.3 & 43.8 & 1.6 & 1.9 & 1.75 & 1.91 & 1.28 & 1.11 & $+$0.43 & $+$0.34 \\
DART & 47.2 & 54.2 & 2.9 & 3.7 & 1.83 & 1.89 & 0.98 & 0.84 & $+$0.18 & $+$0.06 \\
ApET & 61.6 & 64.2 & 2.5 & 2.6 & 2.25 & 2.31 & 0.83 & 0.79 & $+$0.18 & $+$0.15 \\
\bottomrule
\end{tabular}
\end{table*}

\paragraph{Decision criterion.}
\Cref{tab:supp_criterion} lists the quantities behind \cref{fig:criterion}.
A prediction counts as yes when LMMs-Eval scores it as yes, and $d'$ and $c$ use the log-linear correction, which adds 0.5 to the number of yes answers and 1 to the number of questions of each kind.
On the 9,000 POPE questions at the 5\% budget, the hit rate of the base receiver falls from 77.9\% with all tokens to between 34.3\% and 63.8\% under the ten compressors, while its false-alarm rate stays between 1.6\% and 3.9\%, against 3.0\% with all tokens.
\method lowers the criterion by 0.04 to 0.17, which undoes 15\% to 42\% of its rise from the full-token value.
A receiver that kept the full-token threshold on the likelihood ratio, $\ln\beta = c\,d' = 1.48$ for the base receiver, would have the criterion $\ln\beta / d'$ at sensitivity $d'$, and the excess in \cref{tab:supp_criterion} is the criterion minus this value.
The base receiver lies 0.03 to 0.43 above it, and \method removes 15\% to 90\% of this excess under the training-free compressors and all of it under VisionSelector, where it is 0.03.
The sensitivity changes by at most 0.08, except under FastV, where the adapter also changes which tokens are pruned and $d'$ rises by 0.16.

\paragraph{Selection and receiver.}
With the base receiver, GOTS is 13.6, 15.0 and 11.3 points above random selection at the 5\%, 10\% and 20\% budgets, so selection remains the larger factor.
Apart from GOTS and VisionSelector, which gain least, the gain does not follow the retention of a compressor with the base receiver: DivPrune, the second-best training-free compressor at 5\%, gains the most.
At the 5\% budget, random selection with the \method receiver reaches 69.2, above DivPrune with the base receiver at 68.2.
Across the nine training-free compressors, the ranking on single benchmarks changes in 23 of 24 benchmark and budget pairs, with a mean Kendall $\tau_b$ of 0.71, while the best compressor by mean retention stays the same.

\section{LLaVA-OneVision-1.5-8B}
\label{sec:supp_llava}

\Cref{tab:supp_llava} lists all scores behind \cref{tab:llava}.
\method uses the data, simulator, adapter and hyperparameters of Qwen2.5-VL-7B without any tuning, with LoRA on the query and value projections of the 36 layers of its language model, which amounts to 7.67M parameters or 0.09\% of the model, and one epoch takes 8.6 hours on one RTX 4090.
The evaluation protocol is the same as on Qwen2.5-VL-7B.
Of the 72 scores under compression, 52 rise, 2 are unchanged and 18 fall.
Measured in percent of the full-token score, the gains are largest on POPE, OCRBench and DocVQA, 4.5\%, 3.8\% and 3.1\% on average, while MME and MMMU change by $-$0.1\% on average and account for 11 of the decreases; the other seven are under FastV, on OCRBench, TextVQA and AI2D.

\section{Cost}
\label{sec:supp_cost}

\begin{table*}[t]
\centering
\caption{Inference cost on the first 500 DocVQA validation questions on one RTX 4090, single process, FlashAttention-2. Prefill is the first forward pass, including the vision encoder and the compressor; latency is the whole generation; memory is the peak allocated GPU memory. Means over 490 questions after 10 warm-up questions. Merged is the deployment form of \method; LoRA keeps the adapter unmerged.}
\label{tab:supp_infer}
\small
\setlength{\tabcolsep}{4.2pt}
\begin{tabular}{@{}l r rrr rrr rr rr@{}}
\toprule
 & & \multicolumn{3}{c}{Prefill (ms)} & \multicolumn{3}{c}{Latency (ms)} & \multicolumn{2}{c}{Memory (GiB)} & \multicolumn{2}{c}{Answer tokens} \\
\cmidrule(lr){3-5}\cmidrule(lr){6-8}\cmidrule(lr){9-10}\cmidrule(l){11-12}
Compressor & Budget & Base & Merged & LoRA & Base & Merged & LoRA & Base & Merged & Base & Merged \\
\midrule
Full tokens & 100\% & 355.0 & 354.2 & 357.0 & 467.4 & 466.4 & 488.7 & 16.23 & 16.23 & 5.30 & 5.38 \\
\midrule
DivPrune & 5\% & 159.2 & 159.3 & 160.1 & 253.8 & 264.7 & 283.0 & 15.74 & 15.74 & 4.54 & 5.03 \\
 & 10\% & 170.7 & 170.7 & 171.6 & 274.1 & 279.1 & 301.9 & 15.74 & 15.74 & 4.99 & 5.28 \\
 & 20\% & 204.0 & 203.8 & 205.2 & 311.1 & 312.3 & 335.7 & 15.74 & 15.74 & 5.14 & 5.32 \\
\midrule
FastV & 5\% & 174.8 & 174.5 & -- & 269.2 & 276.6 & -- & 16.47 & 16.47 & 4.51 & 4.82 \\
 & 10\% & 181.6 & 181.4 & -- & 280.4 & 285.0 & -- & 16.47 & 16.47 & 4.66 & 4.96 \\
 & 20\% & 206.2 & 205.2 & -- & 319.2 & 312.0 & -- & 16.47 & 16.47 & 5.09 & 5.10 \\
\midrule
VisionZip & 5\% & 263.3 & 262.3 & -- & 363.7 & 366.6 & -- & 19.43 & 19.43 & 4.47 & 4.77 \\
 & 10\% & 272.7 & 272.1 & -- & 382.0 & 389.4 & -- & 19.43 & 19.43 & 4.72 & 5.15 \\
 & 20\% & 297.9 & 297.8 & -- & 412.5 & 411.0 & -- & 19.43 & 19.43 & 5.10 & 5.26 \\
\bottomrule
\end{tabular}
\end{table*}

\begin{table}[t]
\centering
\caption{Training cost on one RTX 4090, for 2,258 steps with a batch of 64 and deleted student inputs unless stated. Passes counts the forward passes of the language model per sample; the vision encoder runs once. Three seeds of \method took 10.7 to 11.0 hours. The zero-filled time comes from the run whose simulator also draws importance-imitating subsets; the same run with deleted inputs took 10.5 hours. Memory is the peak GPU memory reported by nvidia-smi over the first six steps, where the budgets are highest.}
\label{tab:supp_train}
\small
\setlength{\tabcolsep}{4pt}
\begin{tabular}{@{}l c r r@{}}
\toprule
Objective & Passes & Hours & GiB \\
\midrule
\method & 2 & 11.0 & 21.5 \\
Labels, cross-entropy & 1 & 9.1 & 18.7 \\
Self-teacher, milder view & 2 & 10.5 & 22.5 \\
\method, zero-filled inputs & 2 & 10.9 & 22.3 \\
\bottomrule
\end{tabular}
\end{table}

\paragraph{Inference.}
Merging the adapter leaves the architecture of the receiver unchanged, so a compressor costs the same with either receiver.
\Cref{tab:supp_infer} measures this on DocVQA, the benchmark with the largest images, with all tokens and under DivPrune and VisionZip, which select or merge tokens before the language model, and FastV, which prunes inside it.
The three receivers run back to back for every setting.
The prefill time of the merged \method receiver is within 0.5\% of that of the base receiver in all ten settings, and the peak memory is the same.
The end-to-end latency differs by $-2.2\%$ to $+4.3\%$, because the trained receiver gives slightly longer answers under compression, for example 5.03 against 4.54 tokens with DivPrune at 5\%.
Kept unmerged, the adapter adds about 0.5\% to the prefill and 4.5\% to 11.5\% to the latency, mostly in the decoding steps.

\paragraph{Training.}
\Cref{tab:supp_train} compares the training cost of the objectives.
The frozen teacher pass makes \method take 1.9 hours longer than cross-entropy training, which has no teacher pass, and adds 2.8\,GiB of memory.
A self-teacher has the same two passes and costs about as much.
Zero-filling the pruned tokens keeps the student sequence at full length and needs 0.8\,GiB more memory than deleting them.

\section{Training seeds}
\label{sec:supp_seeds}

\begin{table*}[t]
\centering
\caption{Mean retention $\E$ of three training seeds of the final configuration on Qwen2.5-VL-7B. Seed 1 is the run reported in the main text. Drop is the largest full-token drop in percent, on MME for all three seeds.}
\label{tab:supp_seeds}
\small
\setlength{\tabcolsep}{3.4pt}
\begin{tabular}{@{}l rrr rrr rrr rrr rr@{}}
\toprule
& \multicolumn{3}{c}{DivPrune} & \multicolumn{3}{c}{Random} & \multicolumn{3}{c}{FastV} & \multicolumn{3}{c}{GOTS} & & \\
\cmidrule(lr){2-4}\cmidrule(lr){5-7}\cmidrule(lr){8-10}\cmidrule(lr){11-13}
Receiver & 5\% & 10\% & 20\% & 5\% & 10\% & 20\% & 5\% & 10\% & 20\% & 5\% & 10\% & 20\% & $\Pfac$ & Drop \\
\midrule
Base receiver & 68.2 & 79.1 & 88.9 & 63.7 & 71.5 & 82.3 & 67.7 & 78.1 & 88.2 & 77.3 & 86.5 & 93.6 & 100.0 & -- \\
\method, seed 1 & 74.0 & 84.0 & 92.5 & 69.2 & 77.7 & 86.8 & 72.4 & 81.9 & 90.0 & 80.4 & 88.7 & 95.3 & 100.1 & $-$1.1 \\
\method, seed 2 & 74.2 & 84.0 & 92.4 & 69.2 & 77.6 & 86.9 & 72.4 & 81.8 & 90.0 & 80.8 & 88.9 & 95.3 & 100.1 & $-$1.1 \\
\method, seed 3 & 74.0 & 83.9 & 92.4 & 69.2 & 77.7 & 86.6 & 72.2 & 81.9 & 90.1 & 80.6 & 88.9 & 95.4 & 100.2 & $-$0.7 \\
\bottomrule
\end{tabular}
\end{table*}

We train the final configuration with two more seeds, which change the initialization of the adapter, the order of the training samples and the sampled views, and evaluate all three with DivPrune, random selection, FastV and GOTS (\cref{tab:supp_seeds}).
Over these 12 settings, the three seeds differ by at most 0.44 points, with a standard deviation of 0.11 points per setting, and all 36 gains over the base receiver are positive, by at least 1.7 points.
Without GOTS, over the nine settings of \cref{tab:ablation}, they differ by at most 0.38 points.
At full tokens, $\Pfac$ is 100.1, 100.1 and 100.2, and the largest drop is 1.1\%, 1.1\% and 0.7\%, always on MME.
Between two of these seeds, the difference in a single setting has a standard deviation of 0.14 to 0.16 points, about half of the 0.3 points between the two seeds of the zero-filled version in \cref{tab:supp_ablation}.
The two pairs also differ in the student input, the training setup and how they were evaluated, so for the zero-filled ablations we keep the wider band of about 0.6 points.

\section{Further ablations}
\label{sec:supp_ablation}

\begin{table}[t]
\centering
\caption{All ablations with zero-filled student inputs on Qwen2.5-VL-7B, and the step to deleted ones. Changes in $\E$ are against the first row, over DivPrune, random selection, FastV and GOTS; the ``Ground-truth labels, cross-entropy'' row lacks GOTS. Rows above the student-input block use zero-filled student inputs; the last row of that block is the final configuration. Drop is the largest full-token drop in percent, on MME except in the rows ``Self-teacher on a milder view'' and ``Pruned tokens deleted'', where it is on OCRBench.}
\label{tab:supp_ablation}
\footnotesize
\setlength{\tabcolsep}{2pt}
\begin{tabular}{@{}l rr rr@{}}
\toprule
Variant & $\Delta\E$ & $\Delta\E_{5\%}$ & $\Pfac$ & Drop \\
\midrule
\multicolumn{5}{@{}l}{\textit{Training objective}} \\
Frozen full-input teacher, forward KL & 0.00 & 0.00 & 100.2 & $-$1.1 \\
Ground-truth labels, cross-entropy & $+$0.01 & $+$0.35 & 100.0 & $-$5.8 \\
Self-teacher on a milder view & $-$1.68 & $-$0.72 & 98.0 & $-$6.1 \\
Frozen teacher, reverse KL & $+$0.07 & $+$0.11 & 100.1 & $-$2.2 \\
Frozen teacher, argmax labels & $-$0.08 & $+$0.07 & 100.5 & $-$1.4 \\
\midrule
\multicolumn{5}{@{}l}{\textit{Compression simulator}} \\
Deployed compressor only, DivPrune & $-$1.04 & $-$1.20 & 100.1 & $-$1.5 \\
No spreading generators & $-$0.59 & $-$0.68 & 100.3 & $-$1.1 \\
No random subsets & $+$0.05 & $+$0.21 & 100.0 & $-$1.9 \\
No identity view & $+$0.12 & $+$0.27 & 100.1 & $-$1.7 \\
No importance-similarity subsets & $+$0.18 & $+$0.30 & 100.1 & $-$1.2 \\
\midrule
\multicolumn{5}{@{}l}{\textit{Adapter structure}} \\
One expert per generator, learned router & $-$0.09 & $-$0.17 & 100.2 & $-$1.1 \\
Budget-nested ranks & $-$0.31 & $+$0.15 & -- & -- \\
\midrule
\multicolumn{5}{@{}l}{\textit{Student input}} \\
Zero-filled, single-GPU training & $+$0.02 & $+$0.16 & 100.3 & $-$1.2 \\
Pruned tokens deleted & $+$1.03 & $+$1.40 & 100.2 & $-$0.7 \\
Deleted, no importance-similarity & $+$0.95 & $+$1.22 & 100.1 & $-$1.1 \\
\midrule
\multicolumn{5}{@{}l}{\textit{Noise reference}} \\
Second training seed & $-$0.06 & $+$0.10 & 100.1 & $-$0.9 \\
\bottomrule
\end{tabular}
\end{table}

\begin{table*}[t]
\centering
\caption{Ablations per compressor on Qwen2.5-VL-7B: changes in $\E$ against the first row of each block, averaged over the three budgets. The first two blocks are \cref{tab:ablation}, which averages over DivPrune, random selection and FastV only; the third block repeats three zero-filled ablations with deleted student inputs, against the first row. GOTS was not evaluated for the row marked --. The row with zero-filled pruned tokens in the first block and all rows of the second block use a simulator that also draws the importance-imitating subsets. Drop is the largest full-token drop in percent.}
\label{tab:supp_ablation_pc}
\small
\begin{tabular}{@{}l rrrr rr@{}}
\toprule
Variant & DivPrune & Random & FastV & GOTS & $\Pfac$ & Drop \\
\midrule
\multicolumn{7}{@{}l}{\textit{Deleted student inputs}} \\
\method & 0.00 & 0.00 & 0.00 & 0.00 & 100.1 & $-$1.1 \\
\quad second training seed & $+$0.03 & 0.00 & $-$0.02 & $+$0.23 & 100.1 & $-$1.1 \\
\quad third training seed & $-$0.05 & $-$0.08 & $-$0.05 & $+$0.18 & 100.2 & $-$0.7 \\
Labels, cross-entropy & $-$0.77 & $-$0.52 & $-$0.45 & $-$0.08 & 100.2 & $-$5.5 \\
Trained on DivPrune only & $-$0.17 & $-$0.80 & $-$1.19 & $+$0.26 & 100.1 & $-$0.6 \\
Grid without left-out bands & $+$0.07 & $-$0.02 & $-$0.76 & $+$0.52 & 100.1 & $-$0.9 \\
Importance-imitating subsets added & $-$0.01 & $+$0.17 & $-$0.15 & $+$0.30 & 100.2 & $-$0.7 \\
\quad and pruned tokens zero-filled & $-$1.18 & $-$1.32 & $-$0.79 & $-$0.46 & 100.3 & $-$1.2 \\
\midrule
\multicolumn{7}{@{}l}{\textit{Zero-filled student inputs}} \\
\method, zero-filled inputs & 0.00 & 0.00 & 0.00 & 0.00 & 100.2 & $-$1.1 \\
\quad second training seed & $-$0.07 & $-$0.20 & $+$0.03 & 0.00 & 100.1 & $-$0.9 \\
Labels, cross-entropy & $+$0.02 & $-$0.01 & $+$0.01 & -- & 100.0 & $-$5.8 \\
Self-teacher on a milder view & $-$1.94 & $-$1.17 & $-$1.54 & $-$2.06 & 98.0 & $-$6.1 \\
Frozen teacher, reverse KL & $+$0.04 & $+$0.07 & $+$0.10 & $+$0.06 & 100.1 & $-$2.2 \\
Frozen teacher, argmax labels & $-$0.22 & $-$0.18 & $-$0.15 & $+$0.22 & 100.5 & $-$1.4 \\
Trained on DivPrune only & $-$1.17 & $-$1.46 & $-$1.25 & $-$0.28 & 100.1 & $-$1.5 \\
No grid or farthest-point subsets & $-$0.45 & $-$0.82 & $-$0.83 & $-$0.28 & 100.3 & $-$1.1 \\
No random subsets & $-$0.02 & $+$0.02 & $+$0.19 & $+$0.01 & 100.0 & $-$1.9 \\
No identity view & $+$0.14 & $+$0.12 & $+$0.11 & $+$0.10 & 100.1 & $-$1.7 \\
One expert per generator, routed & $-$0.16 & $+$0.04 & $-$0.21 & $-$0.04 & 100.2 & $-$1.1 \\
\midrule
\multicolumn{7}{@{}l}{\textit{Further runs with deleted student inputs}} \\
Self-teacher on a milder view & $-$7.77 & $-$6.76 & $-$5.56 & $-$7.76 & 93.4 & $-$17.6 \\
No grid or farthest-point subsets & $+$0.08 & $+$0.04 & $-$0.95 & $+$0.52 & 100.3 & $-$0.9 \\
No identity view & $+$0.26 & $+$0.37 & $+$0.04 & $+$0.31 & 100.3 & $-$0.5 \\
\bottomrule
\end{tabular}
\end{table*}

\Cref{tab:supp_ablation_pc} gives \cref{tab:ablation} per compressor, with GOTS for every row except zero-filled cross-entropy, while \cref{tab:ablation} averages every row over DivPrune, random selection and FastV.
\Cref{tab:supp_ablation} lists all ablations with zero-filled student inputs, averaged over all compressors evaluated for a row; the lower block of \cref{tab:ablation} shows a selection of them.
The simulator of these runs also draws subsets that imitate an importance score.
Each row changes one component of the first row; a second seed of that row differs by about 0.3 points per setting, so we treat differences below about 0.6 points in a single setting as noise.

\paragraph{Variants.}
The simulator of the zero-filled reference draws grid, random, farthest-point, identity and importance-imitating views with probabilities 0.4, 0.2, 0.1, 0.15 and 0.15, where an importance-imitating view keeps the $k$ tokens most similar to the mean token feature of the image.
A row that removes generators sets their probabilities to zero and rescales the others; rows other than ``No identity view'' leave the identity view at 0.15.
``Trained on DivPrune only'' replaces all generators except the identity view by DivPrune itself, run on each training image at the drawn budget.
The grid without left-out bands tiles the whole image with cells, draws $k$ of them at random and keeps one random token in each.
Cross-entropy drops the teacher pass and trains the student on the reference response at the same positions and views.
The reverse KL swaps the two arguments of the divergence, and argmax labels train with cross-entropy on the most likely token of the frozen teacher.
The self-teacher is the student itself, with the adapter on, in evaluation mode and without gradients, on a view from the same generator at a budget higher by 0.1; it sees the full input when this budget reaches one and on identity views.
The routed variant has one rank-16 adapter per generator, each trained only on the views of its generator, and a learned router that weights them per token at every adapted projection; it has 15.7M parameters, is not merged, and its simulator draws the three generators with equal probability and no importance-imitating views.
The budget-nested variant splits the rank into two blocks of 8, uses the first at budgets from 15\% to 30\% and both below 15\%, has no adapter at higher budgets and draws its training budgets from these two ranges in equal shares, so it has no full-token row.
The zero-filled runs were trained with DeepSpeed, except the row with single-GPU training, which uses the plain single-GPU setup of the runs with deleted student inputs.

\paragraph{Results.}
Three components are varied with both input forms (\cref{tab:supp_ablation_pc}).
Cross-entropy on ground-truth answers has a largest full-token drop of 5.8\% with zero-filled and of 5.5\% with deleted inputs; under compression it matches the forward KL with zero-filled inputs and trails it by 0.58 points with deleted ones.
Training on DivPrune alone lowers retention by 1.29 and by 0.72 points.
With deleted inputs, it changes retention by $-$0.22, $-$0.38 and $+$0.10 points under DivPrune at the 5\%, 10\% and 20\% budgets, by $-$0.83, $-$1.19 and $-$0.39 points under random selection and by $-$1.52, $-$1.61 and $-$0.45 points under FastV.
The importance-imitating subsets change retention by less than 0.2 points with either input form, within the noise, so the final simulator omits them.

The grid without left-out bands has a lower POPE F1 score than \method in all nine settings of \cref{tab:ablation}, by 0.3 to 3.0 points, and a higher criterion, by 0.01 to 0.09, while $d'$ differs by at most 0.05.
The views of the two generators differ in how often they remove an object entirely.
On 917 COCO images at the training resolution, we take the object categories of an image that cover at least half of some token, and call a category removed by a view when no kept token overlaps it.
At a 20\% budget, the grid generator removes 26.0\% of the categories, against 6.7\% for the grid without bands, 9.1\% for random subsets, 6.2\% for farthest-point subsets and 4.0\% for DivPrune; at 30\%, the shares are 9.1\%, 2.5\%, 3.8\%, 2.4\% and 1.1\%.
Under GOTS, the grid without bands, the simulator without grid and farthest-point subsets and training on DivPrune alone are 0.3 to 0.5 points above the first seed of \method, whose other two seeds are 0.2 points above it there, so these variants do not lose under every compressor, and their losses are largest under FastV.

The reverse KL and argmax pseudo-labels from the frozen teacher reach the same retention under compression as the forward KL, with largest full-token drops of 2.2\% and 1.4\% against 1.1\%.
A self-teacher on a milder view loses 1.68 points under compression and lowers $\Pfac$ to 98.0.
Removing the grid and farthest-point generators lowers retention by 0.59 points, while removing random subsets or the identity view leaves retention unchanged and raises the largest full-token drop to 1.9\% and 1.7\%.
Splitting the adapter into one expert per generator with a learned router does not help, and the router stays close to uniform with a normalized entropy of 0.97.
Reserving separate ranks for low budgets does not help either.
The receiver seems to learn one skill that serves all generators and budgets.
The zero-filled row with single-GPU training uses the training setup of the two rows with deleted student inputs and differs from the first row by 0.02 points, so the gain of deletion does not come from that setup.

The third block of \cref{tab:supp_ablation_pc} repeats three more of the zero-filled ablations with deleted student inputs.
A self-teacher on a milder view loses far more than with zero-filled inputs: 6.70 points over the nine settings of \cref{tab:ablation}, and $\Pfac$ falls to 93.4, with MME 17.6\% below the base model.
Its training loss stays below that of \method, 0.04 against 0.23 over the last tenth of training, so it fits its objective and drifts because nothing ties it to the base model.
Removing the grid and farthest-point subsets lowers retention by 0.95 points under FastV, changes it by less than 0.1 points under DivPrune and random selection and raises it by 0.52 points under GOTS; over the nine settings of \cref{tab:ablation} it loses 0.28 points, against 0.70 with zero-filled inputs.
Removing the identity view changes retention by $+$0.22 points and does not raise the largest full-token drop, which is 0.5\% against 1.1\% for \method, so the larger drop without it in the zero-filled block does not carry over to deleted inputs.

\section{Adding a task loss to the distillation objective}
\label{sec:supp_cemix}

\begin{table}[t]
\centering
\caption{Qwen2.5-VL-7B with zero-filled student inputs and the simulator of the ablation study. The DivPrune and random columns give $\E$; MME is the full-token change in points and Yes the full-token rate of yes answers on MME.}
\label{tab:supp_cemix}
\small
\setlength{\tabcolsep}{1.9pt}
\begin{tabular}{@{}l rrrr rrr@{}}
\toprule
& \multicolumn{2}{c}{DivPrune} & \multicolumn{2}{c}{Random} & & & \\
\cmidrule(lr){2-3}\cmidrule(lr){4-5}
Objective & 5\% & 10\% & 5\% & 10\% & $\Pfac$ & MME & Yes \\
\midrule
Base receiver & 68.2 & 79.1 & 63.7 & 71.5 & 100.0 & 0.0 & 49.5 \\
Forward KL & 72.4 & 83.0 & 67.5 & 76.6 & 100.2 & $-$26.5 & 51.2 \\
Forward KL $+\,0.2$ CE & 72.7 & 82.9 & 68.3 & 76.6 & 100.2 & $-$45.0 & 51.9 \\
CE only & 73.4 & 82.7 & 67.4 & 76.7 & 100.0 & $-$136.9 & 57.2 \\
\bottomrule
\end{tabular}
\end{table}

Token-Budget Distillation~\cite{guo2026tbd} trains a compressed student with a task loss on reference answers together with distillation from a full-token teacher, the frozen model with its adapter switched off.
Its teacher is the same as ours, so the main difference in the objective is the task loss.
We test this difference in our pipeline by adding cross-entropy on the reference answers, with weight 0.2, to the forward KL of \method.
Everything else is unchanged, including the training sets, simulator, adapter and seed.

\Cref{tab:supp_cemix} shows that the task loss does not change retention under compression.
Over the four settings, the mixed objective is 0.23 points above the forward KL alone and cross-entropy alone is 0.20 points above it, both within the seed noise of about 0.6 points per setting.
The task loss does change full-token behavior.
The MME drop grows from 27 points with the forward KL to 45 points with the mixed objective and 137 points with cross-entropy alone, and the rate of yes answers on MME moves away from the base model in the same order.
This matches the main ablation: the simulated compression decides the gain, and the training target decides what the gain costs at full tokens.
Token-Budget Distillation also uses a margin loss anchored on the reference answer and distills only where the teacher is correct and confident, which we do not reproduce here.

\section{Positions of the kept tokens}
\label{sec:supp_positions}

\begin{table}[t]
\centering
\caption{The same kept tokens in two input forms on Qwen2.5-VL-7B at a 5\% budget: POPE and TextVQA accuracy on 1,000 and 800 questions, DocVQA ANLS on 600.}
\label{tab:supp_positions}
\small
\setlength{\tabcolsep}{3pt}
\begin{tabular}{@{}ll rrr rrr@{}}
\toprule
& & \multicolumn{3}{c}{DivPrune} & \multicolumn{3}{c}{Random} \\
\cmidrule(lr){3-5}\cmidrule(lr){6-8}
Receiver & Form & POPE & Text & Doc & POPE & Text & Doc \\
\midrule
\multirow{2}{*}{Base} & Delete & 76.3 & 49.2 & 36.9 & 75.0 & 34.9 & 26.2 \\
 & Pack & 77.0 & 49.8 & 37.0 & 75.3 & 35.2 & 25.6 \\
\midrule
\multirow{2}{*}{\method} & Delete & 79.4 & 56.1 & 47.2 & 78.1 & 41.7 & 38.9 \\
 & Pack & 80.3 & 56.6 & 47.1 & 77.8 & 42.3 & 38.4 \\
\bottomrule
\end{tabular}
\end{table}

Deleting the pruned tokens keeps the original M-RoPE positions of the kept tokens, so the language model sees an image whose positions skip over the removed tokens.
To test whether the skipped positions cost accuracy, we renumber the positions of the same kept tokens into a grid without gaps.
Rows that keep at least one token are ranked in order, tokens within a row are numbered from left to right, and the text after the image starts right after the packed grid, as it would after a small image.
The kept tokens come from random and DivPrune selection at a 5\% budget, and both forms are evaluated on the same questions with the scoring of the main evaluation.

\Cref{tab:supp_positions} shows that packing changes the base receiver by $-0.6$ to $+0.7$ points.
With 95\% intervals from a bootstrap over images, the changes on TextVQA and DocVQA include zero, and those on POPE reach zero at their lower end.
For \method the changes range from $-0.5$ to $+0.9$ points, and only the $+0.9$ on DivPrune POPE has an interval that excludes zero, from $+0.2$ to $+1.7$.
On the same kept tokens in the deletion form, \method gains 3.1 points on POPE, 6.8 to 6.9 points on TextVQA and 10.3 to 12.7 points on DocVQA, an order of magnitude more than packing.
Packing also shifts the columns of different rows against each other, so this test shows only that removing the skipped positions does not help the receiver, not that the layout of the kept tokens is irrelevant.

\paragraph{Zero-filled inputs.}
In a third form, the pruned tokens stay in the sequence and their embeddings are set to zero, which is the student input of the zero-filled ablations.
On the kept tokens of \cref{tab:supp_positions}, the base receiver then scores 0 on the 1,000 POPE questions and on the first 200 questions of TextVQA and of DocVQA, under both selections: on POPE its first token is never yes or no, and its text answers are strings of unrelated word pieces.
The receiver trained with zero-filled inputs can read them, with 75.4, 48.5 and 32.0 on POPE, TextVQA and DocVQA under DivPrune, but it scores higher on the deleted form of the same tokens, 78.8, 55.5 and 43.9, where \method reaches 79.4, 56.1 and 47.2.

\section{The code-reading experiment}
\label{sec:supp_readout}

\begin{table*}[t]
\centering
\caption{The code-reading experiment on Qwen2.5-VL-7B: codes read exactly out of 800, with the share in percent in parentheses. Tokens come from the labelled image, except those marked $^{\ast}$, which come from the original image; in the third row only the tokens other than the label tokens do.}
\label{tab:supp_readout_all}
\small
\setlength{\tabcolsep}{6pt}
\begin{tabular}{@{}l rr rr@{}}
\toprule
 & \multicolumn{2}{c}{Large font} & \multicolumn{2}{c}{Small font} \\
\cmidrule(lr){2-3}\cmidrule(l){4-5}
Kept tokens & Base & \method & Base & \method \\
\midrule
Whole image & 783 (97.9) & 787 (98.4) & 727 (90.9) & 718 (89.8) \\
Label tokens only & 788 (98.5) & 786 (98.3) & 619 (77.4) & 651 (81.4) \\
Label tokens and all other tokens$^{\ast}$ & 779 (97.4) & 778 (97.3) & 554 (69.3) & 584 (73.0) \\
\midrule
Two rings around the label & 176 (22.0) & 248 (31.0) & 263 (32.9) & 322 (40.3) \\
One ring around the label & 95 (11.9) & 141 (17.6) & 209 (26.1) & 249 (31.1) \\
\midrule
Positions of the first ring$^{\ast}$ & 0 (0.0) & 0 (0.0) & 0 (0.0) & 0 (0.0) \\
Random 5\% of the positions outside the label$^{\ast}$ & 0 (0.0) & 0 (0.0) & 0 (0.0) & 0 (0.0) \\
\bottomrule
\end{tabular}
\end{table*}

\begin{figure*}[t]
  \centering
  \includegraphics[width=\linewidth]{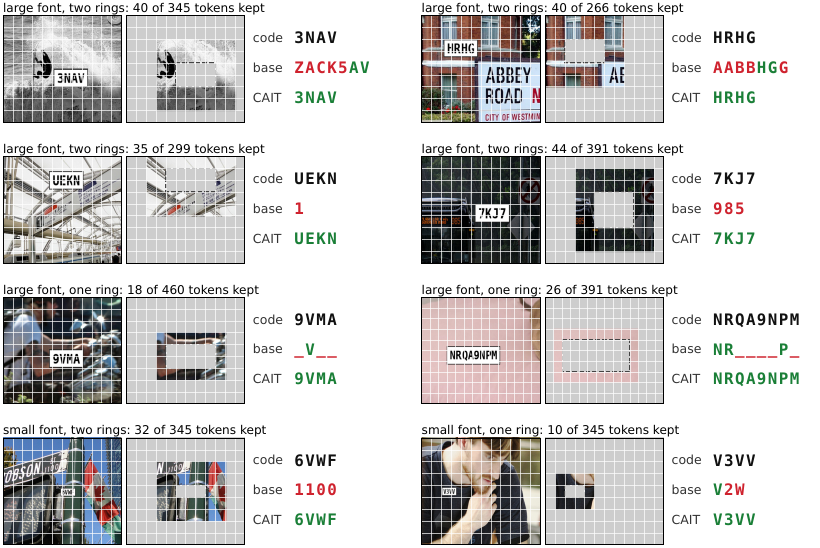}
  \caption{Readings of the pasted code from the tokens around the label, on images where the base receiver gets at least half of the characters wrong and \method reads the code. In each example, left: the image around the label; middle: the tokens that the language model receives, with the label region dashed; right: the code and the two readings, with matching characters in green, wrong ones in red and missing ones as red underscores. The vision encoder sees the labelled image, and none of the kept tokens contains a label pixel.}
  \label{fig:supp_readout}
\end{figure*}

\paragraph{Images and labels.}
The experiment of \cref{sec:problem} uses 800 images of the COCO validation set, taken in a fixed random order among those with a shorter side of at least 320 pixels and an aspect ratio of at most two.
Each image gets one label at a random position: a white rectangle with a dark border and a black code, drawn with a fixed seed from 25 letters and digits that leave out look-alikes such as 0 and O.
Half of the codes have four characters and half have eight.
The font size is 32 pixels in the large setting and 14 pixels in the small one, measured on the image as the vision encoder receives it, where one token covers $28\times28$ pixels; the two settings share the images and the codes.
The receiver is asked ``What is the code written on the white label?'' with the short-answer instruction of the benchmarks and greedy decoding, and a reading is correct when it equals the code after upper-casing and removing all characters other than letters and digits.
The character error rate is the edit distance between this reading and the code, divided by the length of the code.

\paragraph{Kept tokens.}
The label tokens are all tokens whose cell overlaps the label: a median of 12 and 21 tokens for four and eight characters in the large font, 3.1\% and 5.4\% of the tokens of the image, and of 4 and 6 tokens in the small font.
The vision encoder runs on the labelled and on the original image, so every kept token can carry the label or not.
A ring consists of the tokens within one or two tokens of a label token in either direction, without the label tokens, a median of 20 and 46 tokens in the large font and of 14 and 32 in the small one; they come from the labelled image and their cells do not overlap the label.
Two controls take all their tokens from the original image, at the positions of the first ring or at a random 5\% of the positions outside the label, so they carry nothing of the code.
Kept tokens enter the language model in deployment form, with the other tokens deleted and the original positions kept, and both receivers read the same tokens.

\paragraph{Results.}
\Cref{tab:supp_readout_all} lists all conditions.
With the large font the label tokens are enough for both receivers, and adding all other tokens of the original image changes little.
With the small font the label tokens no longer suffice, and tokens of the original image do not help, since they carry nothing of the code.
From the rings, which have no direct evidence, both receivers read part of the codes, \method more than the base receiver in all four cases, and neither reads any code in the two controls.
Where the direct evidence is kept, the two receivers are close in the large font, within four codes of each other, while in the small font \method reads 9 codes fewer from the whole image and 32 more from the label tokens alone.

\paragraph{Spread in the encoder output.}
The heat map of \cref{fig:teaser} compares the encoder outputs of two labelled images that differ only in the characters: the same label at the same position with another code of the same length.
For each token it shows the norm of the difference between the two outputs, divided by the median norm of the token outputs of the image.
On 200 of the images, this relative change averages 0.57 on the label tokens and 0.25, 0.18, 0.14 and 0.11 at distances of one to four tokens from them in the large font, and 0.74 on the label tokens and 0.30, 0.17, 0.13 and 0.09 at these distances in the small font; 66\% and 78\% of the squared change lies outside the label tokens.
A change of the output does not show that the code can be read from a token, which is what the readings from the rings test.

\paragraph{Examples.}
\Cref{fig:supp_readout} shows readings from one or two rings of tokens around the label.
\method reads the code exactly while the base receiver has a character error rate of at least 0.5 on 18 and 6 images with large font and two or one ring, and on 4 and 7 images with small font; the reverse happens on 0, 1, 0 and 1 images.
The figure shows, in each of these settings, the images with the highest character error rate of the base receiver: four with large font and two rings, two with large font and one ring, and one each with small font and two or one ring.
In these examples the base receiver reads only a few characters, or text from elsewhere in the image such as the street sign next to HRHG, while \method reads the whole code from the same tokens.

\section{Token sets of the POPE experiments}
\label{sec:supp_tokensets}

The controlled POPE analyses keep hand-built token sets instead of the output of a compressor, so that we control which evidence reaches the receiver.
The graded sets below are used in \cref{sec:problem,sec:exp}, and the random, background and object views only in \cref{sec:supp_allq}.
Both start from 500 COCO images of POPE.
Every set has the size $k = \max(1, \lfloor bN \rfloor)$ that random selection keeps at budget $b$, where $N$ is the number of visual tokens of the image after the $2\times2$ merge.
The vision encoder always runs on the whole image.
The kept tokens enter the language model in deployment form, with the other tokens deleted and the original positions kept, and both receivers see the same tokens in one process.
Answers are read from the first answer token as in lmms-eval: the hit rate is the rate of yes answers to questions about present objects, and the false-alarm rate the rate of yes answers to questions about absent objects.

\paragraph{Token labels.}
A visual token is covered by a set of instance masks when they cover more than half of it, and touched when the instance masks of the image cover more than 1\% of it.
Background tokens are those whose $3\times3$ neighbourhood contains no touched token, so they neither contain nor border any object.
This excludes every object of the image, not only the one a question asks about.

\paragraph{Random, background and object views.}
The check on all questions in \cref{sec:supp_allq} uses three views per image and budget: $k$ random tokens, $k$ background tokens and $k$ tokens covered by the instance masks of the image, each drawn once with a fixed seed.
337 images have enough background and covered tokens at both 5\% and 10\%.
POPE asks many questions in more than one of its three splits; we keep each question of an image once, which leaves 3,466 questions, of which 29.9\% have the answer yes, and every rate and accuracy counts each of them once.
The sensitivity $d'$ and the criterion $c$ use the log-linear correction, and their 95\% intervals come from 1,000 bootstrap resamples over images.

\paragraph{Graded direct evidence.}
The POPE results of \cref{sec:problem,sec:exp} that do not use all 9,000 POPE questions come from the following sets, which remove the direct evidence of one object step by step.
In each image we take the present object category with the most interior tokens, the tokens whose whole $3\times3$ neighbourhood is covered by the masks of that category, and call $t$ its interior token nearest the centre of the interior region.
The background tokens of the image are shuffled once with a fixed seed, and every set below takes them in this order, so all sets share the same background tokens.
With $k$ tokens to keep, the sets are:
\begin{itemize}
  \item no object token: the first $k$ background tokens;
  \item one isolated object token: $t$ and the first $k-1$ background tokens, so none of the eight neighbours of $t$ is kept;
  \item nine adjacent object tokens: $t$, its eight neighbours and the first $k-9$ background tokens;
  \item nine scattered object tokens: $t$ and eight other tokens covered by the same category, with no two of the nine adjacent, chosen greedily in a fixed random order, and the first $k-9$ background tokens.
\end{itemize}
We keep the images that have such an object and enough background tokens for every set at 5\% and 10\%, with at least three background tokens left in the sets with nine object tokens, which leaves 329 images with 260 to 529 visual tokens.
Nine scattered tokens exist in 266 of them, and the main text uses these 266 images, with the question about the chosen object for the hit rate and the three questions about absent objects, one per POPE split, for the false-alarm rate.
The criterion $c$ and the sensitivity $d'$ use the same counts with the log-linear correction, and their intervals come from 1,000 bootstrap resamples over images.

\begin{table}[t]
\centering
\caption{The graded sets on 266 POPE images at a 5\% budget: hit rate $H$ on the 266 questions about the chosen object and false-alarm rate $F$ on 798 questions about absent objects, in percent, with the sensitivity $d'$ and the criterion $c$. Rows give the kept tokens of the object, next to background tokens; B is the base receiver and C is \method.}
\label{tab:supp_graded}
\footnotesize
\setlength{\tabcolsep}{3.4pt}
\begin{tabular}{@{}l rr rr rr rr@{}}
\toprule
 & \multicolumn{2}{c}{$H$} & \multicolumn{2}{c}{$F$} & \multicolumn{2}{c}{$d'$} & \multicolumn{2}{c}{$c$} \\
\cmidrule(lr){2-3}\cmidrule(lr){4-5}\cmidrule(lr){6-7}\cmidrule(l){8-9}
Object tokens & B & C & B & C & B & C & B & C \\
\midrule
Whole image & 97.7 & 98.1 & 2.5 & 2.4 & 3.92 & 4.01 & $-$0.01 & $-$0.04 \\
Nine scattered & 97.4 & 97.7 & 1.8 & 2.4 & 4.00 & 3.94 & 0.09 & 0.00 \\
Nine adjacent & 92.5 & 94.4 & 2.3 & 2.3 & 3.42 & 3.56 & 0.28 & 0.21 \\
One isolated & 65.0 & 77.1 & 1.3 & 1.9 & 2.61 & 2.80 & 0.92 & 0.66 \\
None & 41.7 & 66.9 & 1.1 & 2.3 & 2.05 & 2.43 & 1.23 & 0.78 \\
\bottomrule
\end{tabular}
\end{table}

\Cref{tab:supp_graded} gives the results on these sets for both receivers at the 5\% budget.
The F1 scores in the bottom right of \cref{fig:teaser}, 57.5 and 77.1, are those of the set without object tokens, with yes as the positive class over the 266 questions about present objects and the 798 about absent ones.

\section{Direct evidence under random selection}
\label{sec:supp_natural}

\begin{table}[t]
\centering
\caption{Random selection at a 5\% budget, split by the number of kept tokens that touch the asked evidence. Gains are in points, with 95\% intervals from 2,000 bootstrap resamples over images.}
\label{tab:supp_natural}
\footnotesize
\setlength{\tabcolsep}{3pt}
\begin{tabular}{@{}l r rr l@{}}
\toprule
Kept tokens on the evidence & $n$ & Base & \method & Gain \\
\midrule
\multicolumn{5}{@{}l}{\textit{POPE, hit rate on present objects (\%)}} \\
None & 159 & 19.5 & 28.9 & $+9.4$ [$+5.3$, $+14.4$] \\
1 or 2 & 131 & 64.1 & 67.2 & $+3.1$ [$+0.7$, $+6.2$] \\
3 to 5 & 84 & 79.8 & 84.5 & $+4.8$ [$+1.2$, $+9.8$] \\
6 or more & 81 & 86.4 & 91.4 & $+4.9$ [$+1.2$, $+10.0$] \\
\midrule
\multicolumn{5}{@{}l}{\textit{TextVQA, accuracy (\%)}} \\
None & 140 & 32.3 & 45.3 & $+13.0$ [$+8.0$, $+18.8$] \\
1 or more & 237 & 42.0 & 47.0 & $+4.9$ [$+0.9$, $+8.7$] \\
\bottomrule
\end{tabular}
\end{table}

The graded sets of \cref{sec:supp_tokensets} are built by hand.
\Cref{tab:supp_natural} repeats the comparison with the sets that random selection keeps at a 5\% budget, on the random subsets of 1,000 POPE and 800 TextVQA questions used for the examples in \cref{fig:examples}.
Each question has one kept set, drawn with a fixed seed, and both receivers answer from it in deployment form.

For POPE, a kept token touches the asked object when the instance masks of that category cover more than 1\% of it.
Of the 500 questions about a present object, 45 ask about a category for which COCO has no instance annotation in the image and are left out.
On the 500 questions about absent objects, the false-alarm rate is 1.8\% for the base receiver and 2.0\% for \method.
For TextVQA, we keep the 377 questions whose answer is found in the OCR boxes that the dataset provides for the image~\cite{singh2019textvqa}, and a kept token touches the answer when its cell overlaps one of these boxes.
OCR can miss further occurrences of the answer in the image, so the group without a kept answer token may still contain direct evidence, which works against the difference we report.

The gain of \method is larger when no kept token touches the evidence, by 5.4 points on POPE, with a 95\% interval of 0.3 to 10.7, and by 8.1 points on TextVQA, with an interval of 1.5 to 15.0.
Among the questions that keep some direct evidence, the gain on POPE does not shrink further as more tokens of the object are kept.
Views without direct evidence are common under random selection: on 971 COCO images, random selection at a 5\% budget keeps no token that touches 24\% of the object categories in an image.
This share is counted on images of the COCO training set at the evaluation resolution, with four random subsets per image, over the object categories that cover at least half of some token, where a token touches a category when it overlaps its instance masks; at the 10\% and 20\% budgets it is 12\% and 4\%.

\section{The criterion on all questions of the images}
\label{sec:supp_allq}

\begin{figure}[t]
  \centering
  \includegraphics[width=\linewidth]{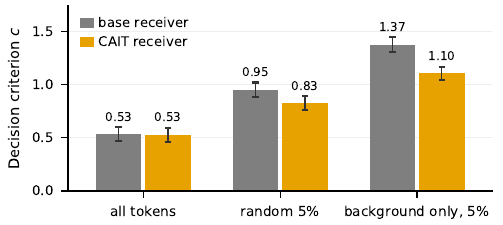}
  \caption{All 3,466 questions of 337 POPE images. Error bars are 95\% bootstrap intervals over images.}
  \label{fig:supp_allq}
\end{figure}

The graded sets of the main text ask about the largest object of each image.
To check that the shift of the criterion does not depend on this choice, \cref{fig:supp_allq} uses all 3,466 questions of 337 images with the random, background and object views of \cref{sec:supp_tokensets}.
With all tokens, the criterion of both receivers is 0.53.
A random 5\% of tokens raises it to 0.95 for the base receiver and 0.83 for \method, and background tokens only raise it to 1.37 and 1.10.
With background tokens only, \method raises the hit rate from 25.9\% to 40.3\% and the false-alarm rate from 1.8\% to 2.5\%, and $d'$ rises by 0.27, with a 95\% interval of 0.18 to 0.36.
With random or covered tokens, $d'$ changes by at most 0.06.
The effects point the same way as on the largest objects, with lower hit rates for both receivers.

\section{Inside the receiver}
\label{sec:supp_inside}

\begin{table}[t]
\centering
\caption{Linear probes on the hidden states of the language model, averaged over layers 16 to 28: the base receiver and the change with \method, at the kept visual tokens and at the answer position. Objects are scored by mean average precision and words by retrieval percentile.}
\label{tab:supp_probe}
\footnotesize
\setlength{\tabcolsep}{4pt}
\begin{tabular}{@{}l rr rr@{}}
\toprule
 & \multicolumn{2}{c}{Visual tokens} & \multicolumn{2}{c}{Answer position} \\
\cmidrule(lr){2-3}\cmidrule(l){4-5}
Kept tokens & Base & Change & Base & Change \\
\midrule
\multicolumn{5}{@{}l}{\textit{Objects, 3,212 COCO images}} \\
All tokens & 0.823 & 0.000 & 0.729 & $+$0.002 \\
Random 5\% & 0.718 & $+$0.005 & 0.621 & $+$0.021 \\
Evidence tokens only & 0.744 & $+$0.003 & 0.682 & $+$0.011 \\
Context tokens only & 0.600 & $+$0.004 & 0.511 & $+$0.044 \\
\midrule
\multicolumn{5}{@{}l}{\textit{Words, 1,467 TextVQA images}} \\
All tokens & 0.861 & $+$0.003 & 0.834 & $-$0.003 \\
Random 5\% & 0.822 & $+$0.004 & 0.806 & $+$0.006 \\
Evidence tokens only & 0.895 & $+$0.001 & 0.852 & $-$0.002 \\
Context tokens only & 0.783 & $+$0.008 & 0.765 & $+$0.020 \\
\bottomrule
\end{tabular}
\end{table}

\begin{table}[t]
\centering
\caption{The two receivers at the first answer token, on 300 questions per benchmark: KL divergence from the prediction of the base receiver with all tokens, and share of the attention of the answer position that goes to the kept visual tokens in the last eight layers. B is the base receiver and C is \method.}
\label{tab:supp_inside}
\footnotesize
\setlength{\tabcolsep}{3.2pt}
\begin{tabular}{@{}ll r rrr rr@{}}
\toprule
 & & & \multicolumn{3}{c}{KL divergence} & \multicolumn{2}{c}{Attention} \\
\cmidrule(lr){4-6}\cmidrule(l){7-8}
Benchmark & Compressor & Budget & B & C & Drop & B & C \\
\midrule
POPE & Random & 5\% & 0.45 & 0.31 & 32\% & 0.021 & 0.021 \\
 &  & 10\% & 0.28 & 0.22 & 24\% & 0.027 & 0.028 \\
 & DivPrune & 5\% & 0.34 & 0.25 & 27\% & 0.032 & 0.031 \\
 &  & 10\% & 0.16 & 0.12 & 28\% & 0.038 & 0.038 \\
\midrule
TextVQA & Random & 5\% & 2.64 & 1.94 & 27\% & 0.195 & 0.219 \\
 &  & 10\% & 1.93 & 1.26 & 35\% & 0.236 & 0.256 \\
 & DivPrune & 5\% & 1.75 & 1.14 & 35\% & 0.228 & 0.240 \\
 &  & 10\% & 0.82 & 0.50 & 39\% & 0.253 & 0.266 \\
\midrule
DocVQA & Random & 5\% & 3.63 & 2.64 & 27\% & 0.279 & 0.291 \\
 &  & 10\% & 2.85 & 1.82 & 36\% & 0.305 & 0.315 \\
 & DivPrune & 5\% & 2.96 & 2.14 & 28\% & 0.285 & 0.287 \\
 &  & 10\% & 1.92 & 1.22 & 36\% & 0.306 & 0.308 \\
\bottomrule
\end{tabular}
\end{table}

\paragraph{Linear probes.}
Linear probes read what the hidden states of the language model contain, for both receivers on the same kept tokens at a 5\% budget.
On 3,212 COCO validation images, the target is the presence of each of the 80 object categories, scored by mean average precision.
On 1,467 TextVQA validation images, the target is the mean input embedding of the words that the OCR annotation of the dataset finds in the image, scored by the rank percentile of the true image among all images, which is 0.5 at chance.
The kept tokens are all tokens, a random 5\%, evidence tokens only or context tokens only, where an evidence token is covered for more than half by an object mask or an OCR box and a context token lies at least one token away from all of them.
The probes are ridge regressions with five-fold cross-validation at two sites: the mean over the kept visual tokens, and the last position of a fixed prompt, where the first answer token is produced.
\Cref{tab:supp_probe} averages them over layers 16 to 28.
On the visual tokens, the two receivers differ by at most 0.008.
At the answer position, with only context tokens kept, the probes improve by 0.044 on natural images and 0.020 on text images, which closes 20\% and 30\% of the gap to the full input; with evidence tokens only, they improve by 0.011 on natural images and not at all on text images.

\paragraph{Attention and predictions.}
\Cref{tab:supp_inside} compares the two receivers at the first answer token on 300 questions each of POPE, TextVQA and DocVQA, under random selection and DivPrune.
The KL divergence from the prediction of the base receiver with all tokens drops by 24\% to 39\%.
The share of attention that the answer position pays to the kept visual tokens, averaged over heads and over the last eight layers, moves by $-0.001$ to $+0.024$.

\begin{table*}[t]
\centering
\caption{Scores at a 10\% budget on Qwen2.5-VL-7B, in the layout of \cref{tab:main}. Each pair of rows differs only in the receiver; the higher score of each pair is in bold, and red subscripts give the gain in mean retention $\E$.}
\label{tab:supp_main_10}
\footnotesize
\setlength{\tabcolsep}{5pt}
\begin{tabular}{@{}l rrrrrrrr l@{}}
\toprule
Compressor & POPE & MME & OCR & DocVQA & TextVQA & AI2D & MMMU & SciQA & $\E$ (\%) \\
\midrule
Full tokens & 86.2 & 2342 & 838 & 94.3 & 82.8 & 93.6 & 50.8 & 87.3 & 100.0 \\
\midrule
\multicolumn{10}{@{}l}{\textit{Selection before the LLM, training-free}} \\
Random & 75.6 & 1967 & 383 & 38.1 & 47.6 & 69.1 & 46.1 & 80.7 & 71.5 \\
\quad + \method & \textbf{77.8} & \textbf{2079} & \textbf{471} & \textbf{50.7} & \textbf{55.5} & \textbf{74.2} & \textbf{47.0} & \textbf{82.0} & \textbf{77.7}\redgain{+6.2} \\
DivPrune~\cite{alvar2025divprune} & 79.3 & 2016 & 477 & 54.0 & 64.7 & 72.8 & \textbf{46.0} & 82.2 & 79.1 \\
\quad + \method & \textbf{81.3} & \textbf{2114} & \textbf{558} & \textbf{65.8} & \textbf{69.8} & \textbf{76.5} & 45.9 & \textbf{82.5} & \textbf{84.0}\redgain{+4.9} \\
PruneSID~\cite{fang2026prunesid} & 79.8 & 1987 & 407 & 44.8 & 53.4 & 69.6 & \textbf{46.4} & 81.8 & 74.7 \\
\quad + \method & \textbf{81.3} & \textbf{2068} & \textbf{455} & \textbf{54.1} & \textbf{58.4} & \textbf{72.6} & 45.2 & \textbf{82.0} & \textbf{78.2}\redgain{+3.5} \\
GOTS~\cite{ling2026gots} & 83.5 & 2172 & 620 & 66.7 & 74.8 & 78.2 & 45.1 & \textbf{82.7} & 86.5 \\
\quad + \method & \textbf{84.1} & \textbf{2196} & \textbf{643} & \textbf{72.1} & \textbf{76.8} & \textbf{80.8} & \textbf{46.6} & 82.4 & \textbf{88.7}\redgain{+2.2} \\
VisionZip~\cite{yang2025visionzip} & 78.7 & 1942 & 405 & 48.4 & 56.4 & 73.2 & 45.8 & \textbf{83.2} & 75.7 \\
\quad + \method & \textbf{79.4} & \textbf{2016} & \textbf{478} & \textbf{55.8} & \textbf{60.8} & \textbf{75.8} & \textbf{46.4} & 83.0 & \textbf{79.4}\redgain{+3.7} \\
PruMerge+~\cite{shang2025prumerge} & 76.8 & 1948 & 411 & 42.3 & 56.6 & 70.6 & 44.8 & 81.2 & 73.9 \\
\quad + \method & \textbf{78.8} & \textbf{2079} & \textbf{473} & \textbf{48.8} & \textbf{62.0} & \textbf{74.6} & \textbf{44.9} & \textbf{82.1} & \textbf{78.2}\redgain{+4.3} \\
\midrule
\multicolumn{10}{@{}l}{\textit{Selection before the LLM, learned}} \\
VisionSelector~\cite{zhu2025visionselector} & 79.6 & 2154 & 644 & 77.3 & 75.4 & 84.9 & 46.4 & \textbf{83.8} & 89.0 \\
\quad + \method & \textbf{80.6} & \textbf{2179} & \textbf{681} & \textbf{79.7} & \textbf{76.7} & \textbf{86.1} & \textbf{49.0} & \textbf{83.8} & \textbf{91.2}\redgain{+2.2} \\
\midrule
\multicolumn{10}{@{}l}{\textit{Selection inside the LLM, training-free}} \\
FastV~\cite{chen2024fastv} & 66.0 & 1941 & 440 & 58.6 & 70.8 & 75.7 & 45.8 & 82.0 & 78.1 \\
\quad + \method & \textbf{71.6} & \textbf{2020} & \textbf{497} & \textbf{61.6} & \textbf{73.0} & \textbf{78.7} & \textbf{47.6} & \textbf{83.3} & \textbf{81.9}\redgain{+3.8} \\
DART~\cite{wen2025dart} & 71.9 & 1981 & 415 & 33.1 & 54.0 & 67.1 & \textbf{46.4} & 81.8 & 71.8 \\
\quad + \method & \textbf{74.8} & \textbf{2055} & \textbf{474} & \textbf{39.1} & \textbf{58.0} & \textbf{69.6} & 46.2 & \textbf{81.9} & \textbf{75.2}\redgain{+3.4} \\
ApET~\cite{ma2026apet} & 79.8 & 2113 & 393 & 54.5 & 55.0 & 75.3 & 45.6 & 82.5 & 77.3 \\
\quad + \method & \textbf{81.0} & \textbf{2177} & \textbf{480} & \textbf{63.2} & \textbf{61.5} & \textbf{77.9} & \textbf{48.4} & \textbf{83.5} & \textbf{82.5}\redgain{+5.2} \\
\bottomrule
\end{tabular}
\end{table*}

\begin{table*}[t]
\centering
\caption{Scores at a 20\% budget on Qwen2.5-VL-7B, in the layout of \cref{tab:main}. Each pair of rows differs only in the receiver; the higher score of each pair is in bold, and red subscripts give the gain in mean retention $\E$.}
\label{tab:supp_main_20}
\footnotesize
\setlength{\tabcolsep}{5pt}
\begin{tabular}{@{}l rrrrrrrr l@{}}
\toprule
Compressor & POPE & MME & OCR & DocVQA & TextVQA & AI2D & MMMU & SciQA & $\E$ (\%) \\
\midrule
Full tokens & 86.2 & 2342 & 838 & 94.3 & 82.8 & 93.6 & 50.8 & 87.3 & 100.0 \\
\midrule
\multicolumn{10}{@{}l}{\textit{Selection before the LLM, training-free}} \\
Random & 80.8 & 2164 & 534 & 58.2 & 62.2 & 77.5 & 47.3 & 83.6 & 82.3 \\
\quad + \method & \textbf{82.0} & \textbf{2215} & \textbf{600} & \textbf{68.6} & \textbf{68.4} & \textbf{80.9} & \textbf{48.0} & \textbf{84.4} & \textbf{86.8}\redgain{+4.5} \\
DivPrune~\cite{alvar2025divprune} & 83.5 & 2199 & 648 & 73.8 & 73.9 & 82.3 & 46.3 & 84.3 & 88.9 \\
\quad + \method & \textbf{84.5} & \textbf{2222} & \textbf{691} & \textbf{80.4} & \textbf{77.4} & \textbf{85.8} & \textbf{49.3} & \textbf{84.5} & \textbf{92.5}\redgain{+3.6} \\
PruneSID~\cite{fang2026prunesid} & 84.4 & \textbf{2124} & 551 & 68.4 & 63.7 & 77.9 & \textbf{47.0} & 83.0 & 84.3 \\
\quad + \method & \textbf{85.2} & 2113 & \textbf{624} & \textbf{75.1} & \textbf{68.8} & \textbf{79.1} & 46.8 & \textbf{84.1} & \textbf{87.4}\redgain{+3.1} \\
GOTS~\cite{ling2026gots} & 85.8 & \textbf{2284} & 715 & 80.9 & 79.8 & 88.0 & 47.4 & 84.9 & 93.6 \\
\quad + \method & \textbf{86.1} & 2251 & \textbf{755} & \textbf{84.5} & \textbf{80.5} & \textbf{89.4} & \textbf{48.8} & \textbf{85.4} & \textbf{95.3}\redgain{+1.7} \\
VisionZip~\cite{yang2025visionzip} & 83.6 & 2164 & 606 & 75.4 & 72.1 & 82.7 & 46.8 & 84.7 & 88.3 \\
\quad + \method & \textbf{83.9} & \textbf{2169} & \textbf{637} & \textbf{79.2} & \textbf{74.8} & \textbf{85.5} & \textbf{47.6} & \textbf{85.4} & \textbf{90.4}\redgain{+2.1} \\
PruMerge+~\cite{shang2025prumerge} & 82.1 & \textbf{2209} & 564 & 60.8 & 68.9 & 77.6 & 46.1 & 83.9 & 84.3 \\
\quad + \method & \textbf{83.0} & 2205 & \textbf{614} & \textbf{68.1} & \textbf{72.2} & \textbf{81.4} & \textbf{46.9} & \textbf{84.4} & \textbf{87.4}\redgain{+3.1} \\
\midrule
\multicolumn{10}{@{}l}{\textit{Selection before the LLM, learned}} \\
VisionSelector~\cite{zhu2025visionselector} & 84.2 & 2291 & 774 & 89.7 & 80.0 & 90.1 & 48.9 & \textbf{85.5} & 96.3 \\
\quad + \method & \textbf{84.5} & \textbf{2292} & \textbf{783} & \textbf{90.2} & \textbf{80.3} & \textbf{90.7} & \textbf{50.4} & 85.2 & \textbf{97.0}\redgain{+0.7} \\
\midrule
\multicolumn{10}{@{}l}{\textit{Selection inside the LLM, training-free}} \\
FastV~\cite{chen2024fastv} & 76.1 & 2153 & 597 & 76.0 & 78.0 & 82.3 & 49.0 & \textbf{82.8} & 88.2 \\
\quad + \method & \textbf{79.3} & \textbf{2170} & \textbf{637} & \textbf{77.0} & \textbf{78.4} & \textbf{84.7} & \textbf{49.9} & 82.5 & \textbf{90.0}\redgain{+1.8} \\
DART~\cite{wen2025dart} & 80.2 & 2139 & 537 & 50.0 & 67.5 & 71.0 & 47.0 & 83.3 & 80.9 \\
\quad + \method & \textbf{81.5} & \textbf{2174} & \textbf{584} & \textbf{55.4} & \textbf{69.3} & \textbf{73.5} & \textbf{47.3} & \textbf{83.5} & \textbf{83.4}\redgain{+2.5} \\
ApET~\cite{ma2026apet} & 83.0 & \textbf{2244} & 610 & 80.4 & 69.1 & 86.4 & \textbf{49.7} & 85.1 & 90.1 \\
\quad + \method & \textbf{83.4} & 2198 & \textbf{643} & \textbf{83.0} & \textbf{72.6} & \textbf{88.0} & 49.4 & \textbf{85.4} & \textbf{91.5}\redgain{+1.4} \\
\bottomrule
\end{tabular}
\end{table*}

\begin{table*}[t]
\centering
\caption{All scores on LLaVA-OneVision-1.5-8B, the setting of \cref{tab:llava}. $\E$ is the mean retention against the base model with all tokens; the higher score of each pair is in bold, and red subscripts give the gain in $\E$.}
\label{tab:supp_llava}
\footnotesize
\setlength{\tabcolsep}{5pt}
\begin{tabular}{@{}l rrrrrrrr l@{}}
\toprule
Compressor & POPE & MME & OCR & DocVQA & TextVQA & AI2D & MMMU & SciQA & $\E$ (\%) \\
\midrule
Full tokens & \textbf{88.4} & \textbf{2245} & \textbf{820} & \textbf{97.0} & \textbf{79.6} & \textbf{94.0} & \textbf{56.6} & \textbf{98.6} & \textbf{100.0} \\
\quad + \method & \textbf{88.4} & 2218 & 805 & 96.8 & 79.5 & 93.6 & 55.6 & \textbf{98.6} & 99.3 \\
\midrule
\multicolumn{10}{@{}l}{\textit{5\% budget}} \\
DivPrune & 76.0 & \textbf{1797} & 303 & 29.9 & 56.6 & 71.2 & \textbf{50.4} & 84.7 & 69.5 \\
\quad + \method & \textbf{79.7} & 1793 & \textbf{355} & \textbf{33.7} & \textbf{59.2} & \textbf{71.9} & 49.9 & \textbf{84.9} & \textbf{71.7}\redgain{+2.2} \\
Random & 73.1 & 1679 & 175 & 17.2 & 27.6 & 68.7 & 49.2 & 81.9 & 59.3 \\
\quad + \method & \textbf{77.1} & \textbf{1688} & \textbf{206} & \textbf{20.4} & \textbf{31.3} & \textbf{69.7} & \textbf{50.1} & \textbf{82.3} & \textbf{61.7}\redgain{+2.4} \\
FastV & 62.0 & \textbf{1641} & \textbf{269} & \textbf{30.7} & \textbf{43.1} & 69.9 & \textbf{50.1} & 78.0 & 63.0 \\
\quad + \method & \textbf{70.4} & 1639 & 261 & \textbf{30.7} & 41.2 & \textbf{70.2} & 49.1 & \textbf{78.8} & \textbf{63.7}\redgain{+0.7} \\
\midrule
\multicolumn{10}{@{}l}{\textit{10\% budget}} \\
DivPrune & 83.6 & \textbf{1915} & 413 & 45.8 & 65.3 & 77.2 & 51.2 & 87.4 & 77.6 \\
\quad + \method & \textbf{85.4} & 1886 & \textbf{466} & \textbf{49.4} & \textbf{66.7} & \textbf{77.5} & \textbf{51.9} & \textbf{87.8} & \textbf{79.4}\redgain{+1.8} \\
Random & 78.6 & \textbf{1806} & 262 & 24.6 & 38.5 & 70.7 & \textbf{50.4} & 85.0 & 65.7 \\
\quad + \method & \textbf{81.3} & 1805 & \textbf{321} & \textbf{29.2} & \textbf{42.6} & \textbf{72.0} & 50.0 & \textbf{85.5} & \textbf{68.4}\redgain{+2.7} \\
FastV & 63.0 & 1789 & \textbf{370} & 45.6 & \textbf{56.3} & \textbf{73.1} & \textbf{50.3} & 81.3 & 70.4 \\
\quad + \method & \textbf{70.7} & \textbf{1809} & 366 & \textbf{47.0} & 54.8 & 72.9 & 50.1 & \textbf{82.6} & \textbf{71.6}\redgain{+1.2} \\
\midrule
\multicolumn{10}{@{}l}{\textit{20\% budget}} \\
DivPrune & 87.2 & 2013 & 545 & 65.3 & 72.9 & 84.5 & 53.0 & 92.3 & 86.4 \\
\quad + \method & \textbf{87.7} & \textbf{2042} & \textbf{582} & \textbf{68.0} & \textbf{73.4} & \textbf{84.8} & \textbf{53.7} & \textbf{92.5} & \textbf{87.8}\redgain{+1.4} \\
Random & 83.0 & \textbf{1984} & 365 & 37.9 & 51.4 & 74.9 & 50.0 & 89.9 & 73.7 \\
\quad + \method & \textbf{84.5} & 1949 & \textbf{430} & \textbf{44.8} & \textbf{54.4} & \textbf{76.1} & \textbf{50.1} & \textbf{90.5} & \textbf{76.3}\redgain{+2.6} \\
FastV & 66.7 & \textbf{1912} & \textbf{491} & 66.7 & \textbf{67.4} & 78.7 & \textbf{51.9} & \textbf{88.1} & 79.8 \\
\quad + \method & \textbf{72.3} & 1897 & 489 & \textbf{67.6} & 66.6 & \textbf{79.0} & 51.1 & \textbf{88.1} & \textbf{80.4}\redgain{+0.6} \\
\bottomrule
\end{tabular}
\end{table*}

\paragraph{An isolated object token.}
On the 329 POPE images of the graded sets of \cref{sec:supp_tokensets}, we take the set with one isolated object token and measure the attention that the answer position pays to this token, divided by the mean attention it pays to the background tokens that are kept in every set.
Relative to the same ratio with all tokens, and averaged over heads and images on a logarithmic scale, this ratio is 2.2 times as large in layers 13 to 19 and 2.6 times in layers 20 to 27 for the base receiver, and 2.3 and 2.6 times for \method.
\method thus leaves this surge unchanged: it mainly changes how much of the remaining evidence reaches the answer, and it barely changes what the visual tokens contain or how much attention the image receives.

\section{All scores}
\label{sec:supp_all}

\Cref{tab:supp_main_10,tab:supp_main_20} list all scores on Qwen2.5-VL-7B at the 10\% and 20\% budgets, which complete \cref{tab:main}, and \cref{tab:supp_llava} lists all scores on LLaVA-OneVision-1.5-8B.

\end{document}